\documentclass{article} 
\usepackage{iclr2027_conference,times}

\usepackage{amsmath}
\usepackage{amssymb}
\usepackage{amsfonts}
\usepackage{mathtools}
\usepackage{amsthm}
\usepackage{bm}
\usepackage{nicefrac}

\usepackage{graphicx}
\usepackage{booktabs}
\usepackage{tabularx}
\usepackage{multirow}
\usepackage{array}

\usepackage[table,dvipsnames]{xcolor}
\definecolor{academicBlue}{rgb}{0.28,0.39,0.55}
\definecolor{academicBack}{rgb}{0.97,0.98,0.99}
\definecolor{opencolor}{RGB}{25,118,210}
\definecolor{basegray}{RGB}{242,243,245}
\definecolor{sectionblue}{RGB}{229,233,241}
\definecolor{mydarkred}{rgb}{0.6,0,0}
\definecolor{myblue}{HTML}{268BD2}
\definecolor{mygreen}{HTML}{658354}
\definecolor{orangeinplot}{HTML}{e29c7a}
\definecolor{purpleinplot}{HTML}{7676a4}
\definecolor{greeninplot}{HTML}{288308}

\definecolor{baserowbg}{HTML}{F2F0EC}
\definecolor{indomainbg}{HTML}{E8D0BC}
\definecolor{multidomainbg}{HTML}{D9E5E2}

\usepackage{enumitem}

\usepackage[ruled,vlined]{algorithm2e}

\usepackage{tcolorbox}
\tcbuselibrary{theorems}

\usepackage{placeins}
\usepackage{wrapfig}

\usepackage{subcaption}

\usepackage[colorlinks,
linkcolor=mydarkred,
urlcolor=RoyalBlue,
citecolor=mydarkred]{hyperref} 
\usepackage{url}

\usepackage{wrapfig}
\title{
HiBlock: Learning Hierarchical Block-Size \\ Policy for Cross-Domain Generalisation in \\ Diffusion Large Language Models
}
\author{%
Yan Jiang, Yanran Tang, Ruihong Qiu, Zi Huang \\
The University of Queensland, Australia \\
\texttt{yan.jiang@uq.edu.au}
}
\iclrfinalcopy
\begin{document}
\maketitle

\begin{abstract}
Recent advances in diffusion large language models (dLLMs) enable efficient block-based generation in single-domain settings, where blocks have fixed sizes and tokens within each block are denoised jointly. However, directly extending fixed-size block decoding to multi-domain scenarios is challenging because different domains naturally favour different block size strategies and no single size performs best across all domains. Recent adaptive block-size methods attempt to address this by adding heuristic rules that extend block boundaries to certain predefined tokens or newline characters. However, these methods rely on external rules and prompt-specific cues, thereby not enabling dLLMs to explicitly learn adaptive block-size selection ability for cross-domain generalisation. To address this, we propose \textbf{HiBlock}, a \textbf{Hi}erarchical \textbf{Block}-size policy learning framework via Group Relative Policy Optimization (GRPO). HiBlock comprises a high-level policy that selects a block-size action and a low-level policy that generates the response under the selected block size, transforming block size from a predefined hyperparameter into a learnable action. During post-training, HiBlock explores diverse block-size actions across GRPO rollouts, while during inference, the learnt policy selects a block size for each input task before response generation. Experiments on 13 benchmarks show its effectiveness in dLLM cross-domain generalisation. The code is available at \href{https://github.com/YanJiangJerry/Block-R1#7-hiblock-hierarchical-block-size-policy}{https://github.com/YanJiangJerry/Block-R1}.
\end{abstract}

\section{Introduction}

\label{sec:introduction}
\begin{wrapfigure}{r}{0.47\textwidth}
\vspace{-0.7cm}
\centering
    \centerline{\includegraphics[width=\linewidth]{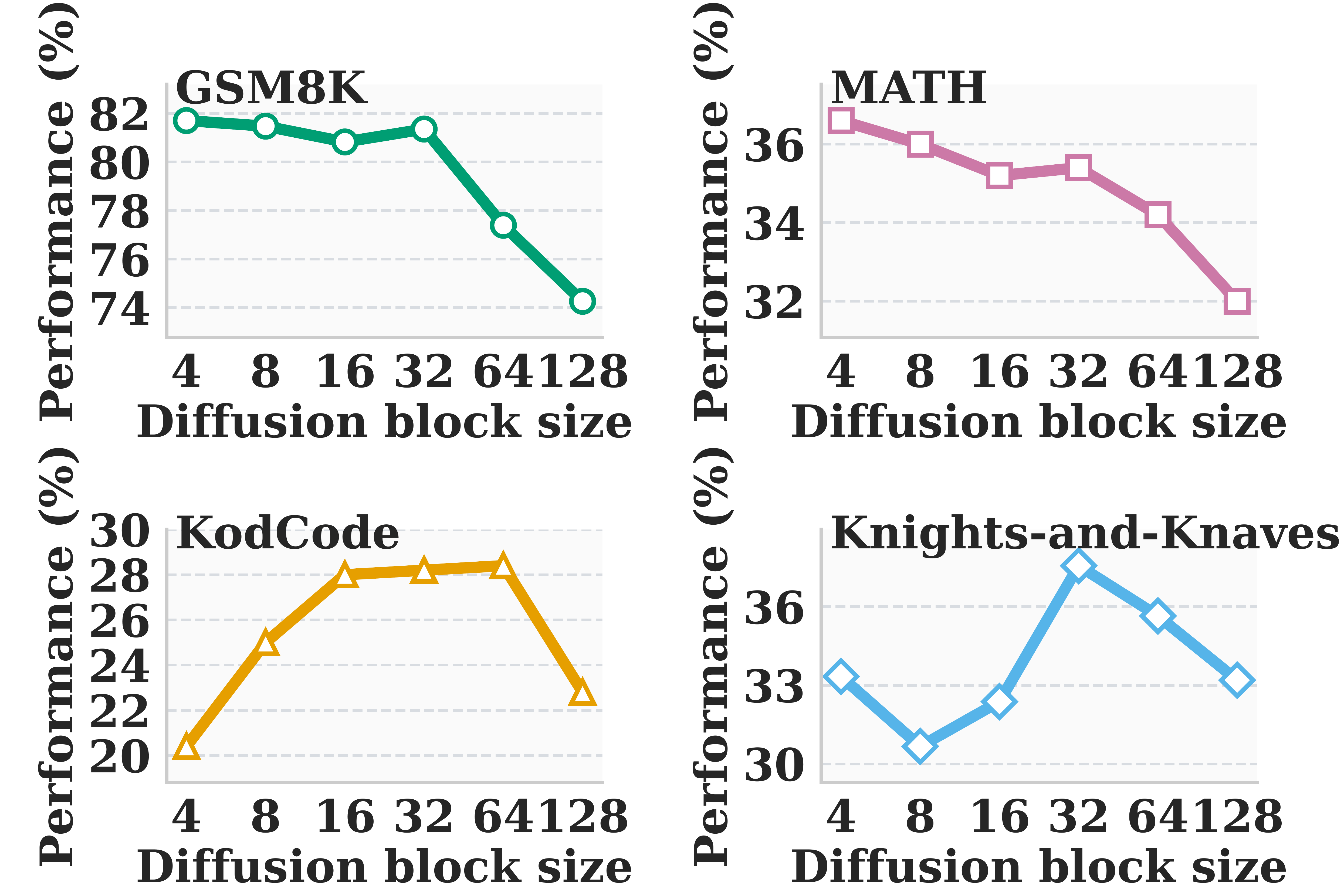}}
    \vspace{-0.3cm}
    \caption{\textbf{Motivation of HiBlock.} The performance of dLLMs varies substantially across block sizes, and no single block size achieves the best performance across all domains.}
    \label{fig:moti}
    \vspace{-0.6cm}
\end{wrapfigure}

Recent advances in diffusion large language models (dLLMs) have enabled efficient and effective block-based reasoning generation through block-wise semi-autoregressive decoding~\citep{nie2025large,dream2025,2025blockdiffusion,bie2025llada20,bie2026llada21,zhu2025llada,wu2025fastdllm,wu2025fastdllmv2}. In this parallel decoding paradigm, blocks are decoded sequentially whilst tokens within each block can be denoised in parallel. Most current dLLMs use a predefined fixed block size throughout training and inference for all domain tasks.
Through empirical observation in Figure~\ref{fig:moti} on LLaDA-8B-Instruct, we reveal that no single block size achieves the best reasoning performance across all domains. This is because tasks from different domains exhibit different reasoning structures and naturally favour distinct block size strategies. Smaller blocks condition more frequently on completed tokens for fine-grained reasoning, whereas larger blocks allow greater within-block decoding parallelism and require fewer sequential block transitions, with efficiency depending on the decoding implementation. Therefore, one predefined block size cannot satisfy the different requirements of all domains.

Most existing dLLM methods adopt a single fixed block size throughout post-training and inference, preventing the dLLM block-based parallel decoding granularity from adapting to different prompts or domains~\citep{zhao2025d1,tang2025wd1,rojas2025gdpo,zhong2026stabilizing,wang2026spg,ou2025espo,wang2025d2,ni2026flexibilitytrap}. \begin{wraptable}{r}{0.5\textwidth}
\centering
\vspace{-0.3cm}
\caption{\textbf{Comparison of existing block size methods.} \textbf{Dyn.} denotes dynamic block sizes, \textbf{Learn.} denotes learnable sample-level block-size policies, \textbf{Ext.} denotes reliance on extra rules or tokens, \textbf{CD gen.} denotes support for cross-domain generalisation. ``--'' denotes not applicable.}
\label{tab:block_size_comparison}
\vspace{-0.3cm}
\scriptsize
\setlength{\tabcolsep}{3pt}
\renewcommand{\arraystretch}{1}
\resizebox{0.9\linewidth}{!}{
\begin{tabular}{@{}lcccc@{}}
\toprule
\textbf{Category} & \textbf{Dyn.} & \textbf{Learn.} & \textbf{Ext.} & \textbf{CD gen.} \\
\midrule
Fixed-block RL methods & $\times$ & $\times$ & -- & $\times$ \\
Dynamic block methods & $\checkmark$ & $\times$ & $\checkmark$ & $\times$ \\
\midrule
\textbf{HiBlock} & $\checkmark$ & $\checkmark$ & $\times$ & $\checkmark$ \\
\bottomrule
\end{tabular}
}
\vspace{-0.3cm}
\end{wraptable}Recent studies introduce dynamic blocks to improve decoding flexibility within a single domain. However, their block-size decisions largely depend on externally specified tokens, such as adding extra block-ending tokens~\citep{b1}, or hand-crafted cues and pre-defined rules, such as locating the next newline character to cut the block~\citep{lu2025adablockdllm}. As in Table~\ref{tab:block_size_comparison}, these methods generally adapt block boundaries within a response via predefined rules or controlled tokens. Yet they typically do not enable dLLMs to jointly learn the block-size policy and the generation policy.


In light of the above discussion, we propose \textbf{HiBlock}, a \textbf{Hi}erarchical \textbf{Block}-Size Policy Learning framework that explicitly learns block-size decisions via a Group Relative Policy Optimisation (GRPO) style objective. HiBlock formulates block-based decoding as a hierarchical policy implemented by the same dLLM. The high-level block-size policy selects a block-size action according to the input, while the low-level block-based decoding policy generates the response under the selected structure. During post-training, HiBlock explores block-size actions within the GRPO rollouts of each prompt and applies the group-relative advantage to both the selected action and its response, jointly optimising block-size selection and response generation. Through multi-domain post-training, HiBlock learns the rich task-dependent block-size preference information on diverse domain tasks. During inference, the learnt high-level policy selects a block-size action for each input task, after which the low-level policy generates the response under the corresponding block size. Extensive experiments across 6 dLLM backbones and 13 benchmarks demonstrate its improved cross-domain generalisation. Our main contributions are:
\begin{itemize}[leftmargin=*,itemsep=0pt,topsep=2pt,parsep=0pt,partopsep=0pt]
\item Our empirical results reveal a \textbf{cross-domain block-size conflict} in dLLM multi-domain RL post-training, where different domains favour different block-size decoding strategies in dLLMs.
\item We propose \textbf{HiBlock}, a novel hierarchical block-size policy learning framework for dLLMs that reformulates block size from a predefined hyperparameter into a learnable policy action.
\item HiBlock can be readily integrated into and improve existing GRPO-based methods for dLLMs.
\item Experiments across 6 dLLMs and 13 benchmarks show improved cross-domain generalisation.
\end{itemize}
\section{Preliminaries}
\label{sec:preliminaries}
We first introduce the notation required to formalise \textbf{adaptive block-size decoding} in multi-domain dLLM post-training. Let $\{\mathcal{D}_d\}_{d=1}^{D}$ denote a collection of domain distributions. A prompt $x\sim\mathcal{D}_d$ belongs to domain $d$, and $o=(o^1,\ldots,o^L)$ denotes its response body of length $L$. The raw block-size candidate set is denoted by $\mathcal{C}_0=\{c_1,\ldots,c_S\}$, where $S$ is the number of candidate block sizes.

\subsection{Diffusion Large Language Models}
\label{sec:dllm}
\paragraph{\textbf{Diffusion training.}}
Let $\theta$ denote the trainable parameters of the dLLM and let $p_\theta$ denote its denoising distribution. Let $\mathcal{D}_{\mathrm{text}}$ denote the clean-text distribution and let $x_0=(x_0^1,\ldots,x_0^L)\sim\mathcal{D}_{\mathrm{text}}$ denote a clean sequence of length $L$. At diffusion time $t\in[0,1]$, let $q_t(\cdot\mid x_0)$ denote the forward corruption distribution and let $x_t\sim q_t(\cdot\mid x_0)$ denote the corrupted sequence. Define the masked-position set as $\mathcal{M}_t=\{i:x_t^i=\texttt{mask}\}$. The denoising objective is defined as:
\begin{equation}
\mathcal{L}_{\mathrm{diff}}(\theta)
=
-\mathbb{E}_{x_0,t,x_t}
\left[
\frac{1}{t}
\sum\nolimits_{i\in\mathcal{M}_t}
\log p_\theta(x_0^i\mid x_t)
\right].
\label{eq:diffusion_loss}
\end{equation}
Here, $t\sim\mathcal{U}[0,1]$, and the factor $1/t$ balances reconstruction losses across diffusion times.

\paragraph{\textbf{Block-based decoding in dLLMs.}}
Block-based dLLMs generate a response through a sequence of fixed-size decoding blocks. The blocks are completed sequentially, while the masked positions within each active block are denoised jointly as:

\begin{tcolorbox}[
  colframe=academicBlue,
  colback=academicBack,
  coltitle=white,
  fonttitle=\bfseries,
  title=Definition 1: Fixed Block-Size Decoding,
  boxsep=1pt, left=2pt, right=2pt, top=1pt, bottom=1pt,
  arc=1mm, auto outer arc,
  label=def:block_decoding
]
Given a response of length $L$ and a block size $c$ satisfying $c\mid L$, block-based generation partitions the response into $K_c=L/c$ blocks:
\begin{equation}
b^{(c)}_k
=
\{(k-1)c+1,\ldots,kc\},
k=1,\ldots,K_c.
\label{eq:block_partition}
\end{equation}
The blocks are completed in increasing order of $k$, while all masked positions within the active block $b^{(c)}_k$ are denoised jointly. Completing the response therefore requires $K_c$ sequential blocks, with each block containing exactly $c$ token positions.
\end{tcolorbox}

Intuitively, increasing $c$ reduces the number of blocks but weakens token-level conditioning within each block. Decreasing $c$ provides finer-grained conditioning but requires more sequential transitions. Block-size selection can therefore affect both decoding efficiency and response quality.

\subsection{Reinforcement Learning for dLLMs}
\label{sec:fixed_block_rl}
Existing reinforcement learning (RL) for dLLM methods~\citep{zhao2025d1,tang2025wd1,rojas2025gdpo,zhong2026stabilizing,wang2026spg,ou2025espo,wang2025d2,ni2026flexibilitytrap} typically optimise dLLM response generation under a single predefined block size, leaving block-size selection outside the learnable action space. Let $\pi_\theta^{\mathrm{resp}}(o\mid x,c)$ denote the block-based decoding policy parameterised by $\theta$ under the predefined block size $c$. Its induced rollout distribution is $P_\theta^{(c)}(o\mid x)=\pi_\theta^{\mathrm{resp}}(o\mid x,c)$. Let $G$ denote the number of rollouts generated for each prompt, and let $\theta_{\mathrm{old}}$ denote the frozen policy parameters used for rollout generation. For each prompt $x$, a response group $o_{1:G}=(o_1,\ldots,o_G)$ is sampled independently from the old policy:
\begin{equation}
o_g
\sim
P_{\theta_{\mathrm{old}}}^{(c)}(\cdot\mid x),
\qquad
g=1,\ldots,G.
\label{eq:fixed_block_rollouts}
\end{equation}

GRPO optimises the sampled response tokens according to their group-relative advantages. Let $o_g^i$ denote the $i$-th token of response $o_g$, and let $\widetilde{o}_{g,t}$ denote its corrupted diffusion state at diffusion time step $t$ under the block partition induced by $c$. The token-level policy ratio is:
\begin{equation}
\rho_{g,i}(\theta)
=
\frac{
p_\theta(o_g^i\mid x,\widetilde{o}_{g,t})
}{
p_{\theta_{\mathrm{old}}}(o_g^i\mid x,\widetilde{o}_{g,t})
}.
\label{eq:prelim_token_ratio}
\end{equation}

The corresponding clipped surrogate is
$\mathcal{S}_\epsilon(\rho,A)
=
\min\{\rho A,\operatorname{clip}(\rho,1-\epsilon,1+\epsilon)A\}$,
where $A$ denotes an advantage value and $\epsilon$ is the clipping range. Let $\widehat{A}_g$ denote the group-relative advantage of rollout $g$, and let $\mathbb{E}_c[\cdot]$ denote the expectation over prompts, response groups, and the diffusion corruption states used to construct $\widetilde{o}_{g,t}$ under block size $c$. The GRPO objective under a fixed block-size constraint is:
\begin{equation}
\begin{aligned}
\mathcal{J}_{\mathrm{GRPO}}(\theta;c)
=
\mathbb{E}_c
\Bigg[
\frac{1}{GL}
\sum_{g=1}^{G}
\sum_{i=1}^{L}
\mathcal{S}_\epsilon
\left(
\rho_{g,i}(\theta),
\widehat{A}_g
\right)
-
\beta D_{\mathrm{KL}}
\Bigg].
\end{aligned}
\label{eq:fixed_block_grpo}
\end{equation}
Here, $D_{\mathrm{KL}}$ denotes the KL divergence between the current and reference policies, and $\beta\geq0$ controls its contribution. The dependence on $c$ indicates that the objective optimises response generation under a predetermined block-based decoding structure rather than learning the block-size decision:

\begin{tcolorbox}[
  colframe=academicBlue,
  colback=academicBack,
  coltitle=white,
  fonttitle=\bfseries,
  title=Definition 2: Block-Based Decoding Policy under a Predefined Block Size,
  boxsep=1pt, left=2pt, right=2pt, top=1pt, bottom=1pt,
  arc=1mm, auto outer arc,
  label=def:fixed_block_policy
]
Given a prompt $x$ and a predefined block size $c$, existing dLLM RL methods learn only the block-based decoding policy under a single fixed $c$:
\begin{equation}
o
\sim
\pi_\theta^{\mathrm{resp}}(\cdot\mid x,c),
\qquad
c\notin\mathcal{A}_{\pi}.
\label{eq:fixed_block_policy}
\end{equation}
Here, $\mathcal{A}_{\pi}$ denotes the learnable action space. Since the block size $c$ lies outside this space, the policy neither learns to select it nor flexibly adapts it across different inputs.
\end{tcolorbox}
A predefined block size affects the rollout distribution $P_\theta^{(c)}(o\mid x)$ and consequently influences the trajectory rewards and group-relative advantages during RL post-training. However, these learning signals optimise only response generation under a single fixed block size. Existing dLLM RL methods therefore learn \textbf{how to generate under a predefined block size strategy}, rather than \textbf{which block size should be selected for different tasks}.

\subsection{Cross-Domain Block-Size Conflict}
\label{sec:block_size_conflict}
In multi-domain RL, tasks from different domains may favour different block sizes. For domain $d$, we define its preferred block-size set as:
\begin{equation}
\mathcal{C}_d^\star
=
\arg\max_{c\in\mathcal{C}_0}
\mathbb{E}_{\substack{
x\sim\mathcal{D}_d,\\
o\sim P_{\theta_{\mathrm{old}}}^{(c)}(\cdot\mid x)
}}
\left[
R_{\mathrm{task}}^{(d)}(x,o)
\right].
\label{eq:domain_preferred_blocks}
\end{equation}
where $R_{\mathrm{task}}^{(d)}(x,o)$ denotes the domain-specific task reward. Thus, $\mathcal{C}_d^\star$ contains the block sizes that maximise the expected task performance in domain $d$. We then formulate our problem definition as:
\begin{tcolorbox}[
  colframe=academicBlue,
  colback=academicBack,
  coltitle=white,
  fonttitle=\bfseries,
  title=Problem: Cross-Domain Block-Size Conflict,
  boxsep=1pt, left=2pt, right=2pt, top=1pt, bottom=1pt,
  arc=1mm, auto outer arc,
  label=def:block_size_conflict
]
The block-size conflict occurs when domains do not share a common preferred block size:
\begin{equation}
\bigcap_{d=1}^{D}\mathcal{C}_d^\star
=
\varnothing.
\label{eq:preference_conflict}
\end{equation}
Therefore, no single block size can maximise the expected task performance across all domains.
\end{tcolorbox}
To address this conflict, HiBlock introduces a \textbf{hierarchical block-size policy} comprising a high-level \textbf{block-size policy} that selects a block-size action for the input task and a low-level \textbf{block-based decoding policy} that generates the response.

\section{HiBlock: Learning Block-Size for Cross-Domain Adaptation}
\label{sec:method}
\begin{wrapfigure}{r}{0.52\textwidth}
\vspace{-0.4cm}
\centering
\centerline{\includegraphics[width=1\linewidth]{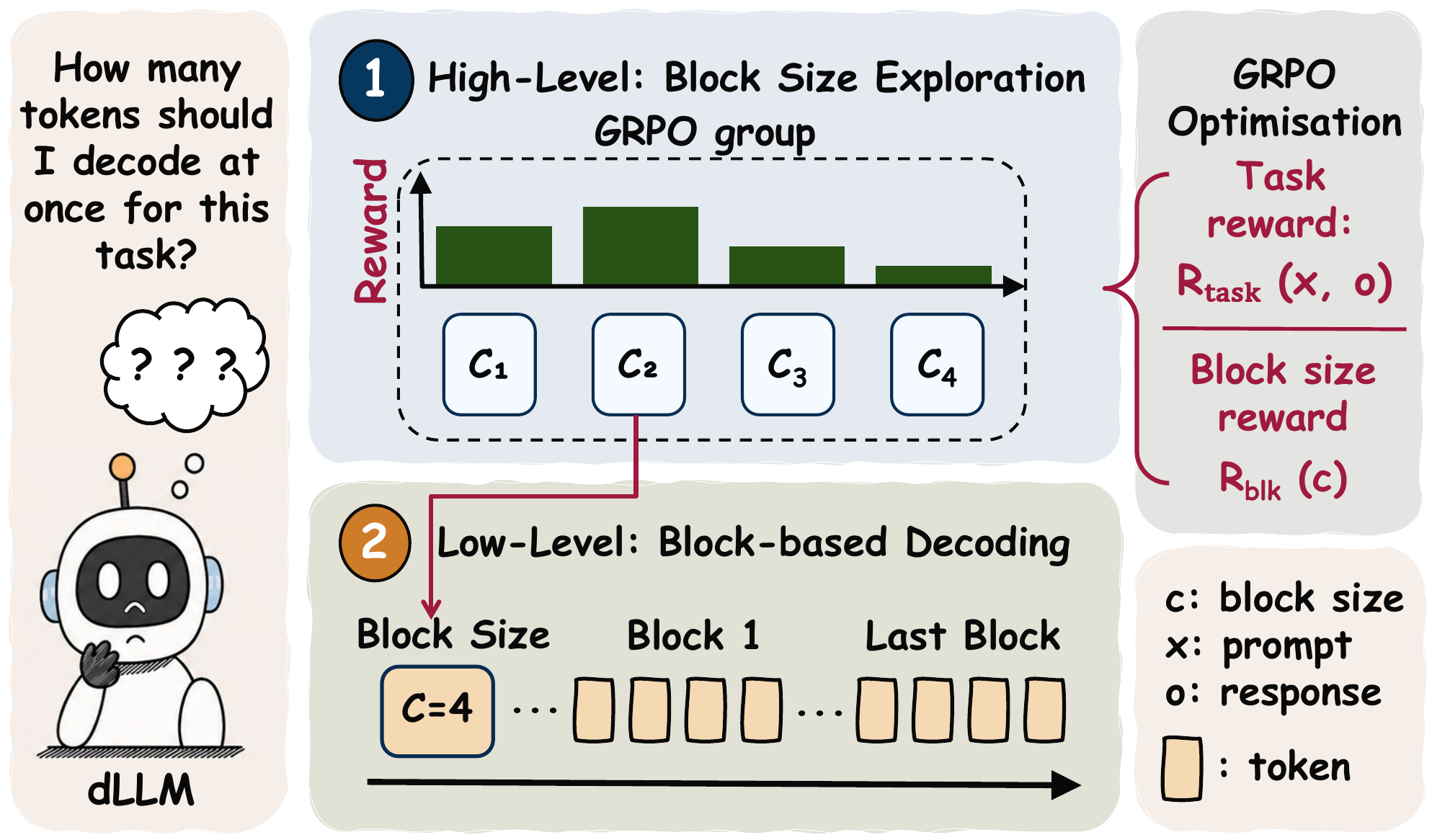}}
    \vspace{-0.3cm}
    \caption{\textbf{Illustration of HiBlock.} Most existing dLLM methods do not explicitly learn input-conditioned block-size selection. HiBlock introduces a hierarchical policy that first selects a block-size action and then generates the response under the selected block size, with both policy levels jointly optimised using a GRPO-style objective.}
    \label{fig:main}
    \vspace{-0.3cm}
\end{wrapfigure}

HiBlock aims to enhance dLLMs' cross-domain generalisation by learning to select different block sizes from multiple source domains with diverse reasoning structures.
As illustrated in Figure~\ref{fig:main}, HiBlock formulates block-based decoding as a \textbf{hierarchical block-size policy} comprising a high-level \textbf{block-size policy} and a low-level \textbf{block-based response-generation policy}. The high-level policy selects a block-size action according to the input task, while the low-level policy generates the response under the selected block size. The detailed algorithm is provided in Algorithm~\ref{alg:HiBlock}.

\subsection{Multi-Domain dLLM Post-Training Setup}
To achieve multi-domain post-training, HiBlock first balances the training data across multiple source domains and formulates block-size selection and block-based response generation as two dependent policy levels for the same dLLMs.

\paragraph{\textbf{Balanced multi-domain data pre-processing.}}
For multi-domain post-training, HiBlock first samples multi-domain data in a balanced way to prevent large domain from dominating the learning process. Let $N_d$ denote the number of training examples in domain $d$, and let $N_{\min}=\min_{d\in\mathcal{D}_{\mathrm{src}}}N_d$, where $\mathcal{D}_{\mathrm{src}}$ denotes the full set of source domains before excluding the target domain. For each domain, we randomly sample $N_{\min}$ examples to obtain $\widetilde{\mathcal{D}}_d=\operatorname{Sample}(\mathcal{D}_d,N_{\min})$. The sampled subsets are then combined and shuffled as:
\begin{equation}
\mathcal{D}_{\mathrm{bal}}
=
\operatorname{Shuffle}\!\left(
\bigcup_{d=1}^{D}\widetilde{\mathcal{D}}_d
\right).
\label{eq:balanced_dataset}
\end{equation}
This balanced training set ensures each domain contributes to multi-domain post-training in a balanced way for learning the block-size policy.

\subsection{Hierarchical Block-size Policy for dLLMs.}
\label{sec:hierarchical_policy}
HiBlock formulates the hierarchical block-size policy into two sequential modules for multi-domain post-training: high-level block-size action selection followed by low-level block-based response generation. Both modules are implemented by the same dLLM rather than by separate networks.

\paragraph{\textbf{(\romannumeral 1) High level: Block-size action selection.}}
For an input prompt $x\sim\mathcal{D}_{\mathrm{bal}}$, the high-level block-size policy selects a block-size action according to the input task. We retain only size in $\mathcal{C}_0$ that are positive and evenly divide the generation length $L$, i.e., $L\bmod c=0$, yielding $\mathcal{C}=\{c\in\mathcal{C}_0:c>0,\ c\mid L\}$. 
Here, $c$ denotes the integer block-size action used for decoding.
The dLLM predicts and generates the block size as $c=f_\theta(x)\in\mathcal{C}$ through constrained denoising of ordinary numerical tokens, without a separate predictor or additional special tokens.

\paragraph{\textbf{ (\romannumeral 2) Low level: Block-based response generation.}}
After the high-level policy selects a block size $c\in\mathcal{C}$, the low-level block-based response generation policy generates the response $o$ conditioned on the input prompt and $c$, which determines the block-based decoding structure for the following response generation. Together, the hierarchical policy over block-size action and response is defined as:
\begin{equation}
\pi_\theta(c,o\mid x)
=
\pi_\theta^{\mathrm{blk}}(c\mid x)
\pi_\theta^{\mathrm{resp}}(o\mid x,c),
\label{eq:HiBlock_factorisation}
\end{equation}
where $\pi_\theta^{\mathrm{blk}}$ denotes the high-level block-size policy and $\pi_\theta^{\mathrm{resp}}$ denotes the low-level block-based response-generation policy. The high-level policy selects the block-size action that determines the decoding structure, while the low-level policy generates the response under that structure. Therefore, block-size selection is integrated into the reasoning trajectory within the same rollout, allowing each block-size action to be evaluated based on its resulting response generation.

\paragraph{\textbf{Balanced block-size exploration.}}
During multi-domain post-training, HiBlock explores different block sizes for each input task $x\sim\mathcal{D}_{\mathrm{bal}}$. Direct sampling from an untrained block-size policy may cover only a few candidates, limiting comparisons among different block sizes. HiBlock therefore balances exploration across $G$ rollouts. For each rollout, a block-size action is randomly selected without replacement from the candidate set, ensuring that every candidate is evaluated once within each exploration cycle. The candidate set is reset after all candidates have been covered. 
For rollout $g$, let $c_g$ denote the selected integer block size. The block size and response trajectory is defined as:
\begin{equation}
y_g=\operatorname{Tok}(c_g)\mathbin{\Vert}o_g,
\quad
\text{with }
o_g\sim
\pi_{\theta_{\mathrm{old}}}^{\mathrm{resp}}
(\cdot\mid x,c_g),
\label{eq:HiBlock_training_rollouts}
\end{equation}
where $\operatorname{Tok}(c_g)$ denotes the original tokeniser output for the decimal representation of $c_g$, $\Vert$ is concatenation of token sequences, and $o_g$ is the block-based response generated under $c_g$. These trajectories are then evaluated and optimised using a GRPO-style objective. During training, candidate block-size actions are assigned by balanced exploration rather than simply sampled from the high-level policy, while during inference, the learnt high-level policy selects the block-size for decoding.

\subsection{Hierarchical Policy Optimisation}
\label{sec:optimisation}
\vspace{-0.1cm}
HiBlock optimises the two-level hierarchical policy with a GRPO-style clipped objective. Specifically, a task reward and a block-size reward first evaluate each block-size and response trajectory. A group-relative advantage is then derived from these balanced trajectories and applied to both the high-level block-size policy and the low-level block-based response-generation policy.

\vspace{-0.2cm}
\paragraph{\textbf{Dual-reward trajectory evaluation.}}
HiBlock evaluates each response trajectory via a task reward and a block-size reward. The task reward $R_{\mathrm{task}}^{(d)}(x,o_g)$ measures the quality of response $o_g$ for input task $x\in\widetilde{\mathcal{D}}_d$ from domain $d$. 
The block-size reward introduces a preference for greater within-block decoding parallelism and is defined as $R_{\mathrm{blk}}(c_g)=c_g/c_{\max}$, where $c_{\max}=\max_{c\in\mathcal{C}}c$. This reduces the tendency of the block-size policy to consistently select small blocks., which require more sequential block transitions. The complete reward for rollout $g$ is:
\begin{equation}
R_{d,g}
=
R_{\mathrm{task}}^{(d)}(x,o_g)
+
\alpha R_{\mathrm{blk}}(c_g),
\label{eq:HiBlock_reward}
\end{equation}
where $\alpha\geq0$ controls the contribution of the block size reward. When candidate responses receive the same task reward, the block-size reward acts as a tie-breaker favouring larger decoding blocks with greater potential parallelism, rather than directly estimating inference latency. For the $G$ trajectories, let $\overline{R}_{d,x}$ and $s_{d,x}$ denote the mean and standard deviation of their rewards. The group-relative advantage is formulated as:
\begin{equation}
\widehat{A}_{d,g}
=
\frac{R_{d,g}-\overline{R}_{d,x}}
{s_{d,x}+\delta},
\label{eq:HiBlock_advantage}
\end{equation}
where $\overline{R}_{d,x}=\frac{1}{G}\sum_{g=1}^{G}R_{d,g}$ and $\delta>0$ ensures numerical stability. $\widehat{A}_{d,g}$ measures the relative performance of the complete block-size and response trajectory within the rollout group. Intuitively, a positive advantage indicates that the block size strategy achieves a higher reward than the group average, suggesting that this block size is more suitable for the input task than others in the group.

\vspace{-0.1cm}
\paragraph{\textbf{Joint hierarchical policy optimisation.}}
HiBlock jointly optimises both policy levels by applying $\widehat{A}_{d,g}$ to all positions in the block-size and response trajectory $y_g$. 
Let $\mathcal{I}_g^{\mathrm{blk}}$ and $\mathcal{I}_g^{\mathrm{resp}}$ denote the numerical action token positions representing $c_g$ and the response token positions, with the complete set of token positions defined as their union $\mathcal{I}_g=\mathcal{I}_g^{\mathrm{blk}}\cup\mathcal{I}_g^{\mathrm{resp}}$. 
For each $i\in\mathcal{I}_g$, $\rho_{g,i}(\theta)$ denotes the current-to-old denoising likelihood ratio of completion token $y_g^i$ at that position. For block-size positions, since the actions are assigned by balanced exploration rather than sampled from the old high-level policy, we adopt this ratio as a proximal clipping term. For response positions, the ratio is estimated using the joint masked-completion surrogate rather than an exact action-conditioned likelihood.
The GRPO-style clipped surrogate $\mathcal{S}_\epsilon$ is then applied using $\widehat{A}_{d,g}$. Let $\mathbb{E}_d[\cdot]$ denote the expectation over input tasks from $\widetilde{\mathcal{D}}_d$, their rollout groups, and the diffusion corruption states used for likelihood estimation. The multi-domain hierarchical policy objective is defined as:
\begin{equation}
\begin{aligned}
\mathcal{J}_{\mathrm{HiBlock}}(\theta)
=
\frac{1}{D}
\sum_{d=1}^{D}
\mathbb{E}_d
\Bigg[
\frac{1}{N_x}
\sum_{g=1}^{G}
\sum_{i\in\mathcal{I}_g}
\mathcal{S}_\epsilon\!\left(
\rho_{g,i}(\theta),
\widehat{A}_{d,g}
\right)
-
\beta D_{\mathrm{KL}}
\Bigg],
\end{aligned}
\label{eq:HiBlock_objective}
\end{equation}
where $N_x=\sum_{g=1}^{G}|\mathcal{I}_g|$ and $\beta\geq0$ controls reference-policy KL regularisation, which can be removed by setting $\beta=0$ following previous work~\citep{tang2025wd1}. 
Both action and response positions receive the same group-relative advantage. Equation~\ref{eq:HiBlock_objective} presents the general GRPO-style objective. In our StableDRL experiments, we apply unconditional clipping and self-normalisation to the joint update.

\textbf{Objective interpretation.} Since block-size actions are assigned through balanced exploration rather than sampled from the old high-level policy, the current/old likelihood ratio at action positions is used for proximal clipping, rather than as an importance-sampling correction for the exploration distribution. Therefore, Eq.~\ref{eq:HiBlock_objective} defines a GRPO-style clipped, advantage-weighted surrogate under balanced exploration, rather than the standard on-policy GRPO objective.

\subsection{Cross-Domain Generalisation through Adaptive Block-Size Selection}
\label{sec:inference}
Learning from tasks with diverse reasoning structures and block-size preferences enables the high-level policy to associate input tasks with suitable block sizes. During inference on a held-out target domain, the learnt high-level policy selects the block size through candidate-constrained denoising:
\begin{equation}
c=f_\theta(x)=\operatorname{Decode}_{\mathcal{C}}\!\left(\pi_\theta^{\mathrm{blk}}(\cdot\mid x)\right),
\label{eq:HiBlock_action_selection}
\end{equation}
where $\operatorname{Decode}_{\mathcal{C}}$ denotes candidate-constrained token denoising using the original dLLM, rather than a separate predictor. The low-level policy then generates the response under this block size:
\begin{equation}
\widehat{o}
\sim
\pi_\theta^{\mathrm{resp}}
(\cdot\mid x,c),
\label{eq:HiBlock_inference}
\end{equation}
where $c\in\mathcal{C}$ determines the block size used to generate $\widehat{o}$. By conditioning block-size selection on each input task, the model can adapt its decoding structure to different reasoning tasks across domains.
Intuitively, HiBlock \textbf{transfers the block-size selection ability learnt across diverse source domains to different target domains.} This enables adaptive block-size decoding without predefined block-size labels, separately trained predictors, block-control tokens, or hand-crafted rules, distinguishing HiBlock from existing block-based methods~\citep{jiang2026blockr1,b1,lu2025adablockdllm}.

\subsection{Complexity Analysis}
\label{subsec:complexity}
\vspace{-0.2cm}
Let $G$ denote the number of rollouts per input. HiBlock uses balanced block-size exploration across $G$ rollouts. During inference, the dLLM selects a block size through candidate constrained denoising before generation. Thus, HiBlock introduces only a small action-selection overhead without changing the asymptotic complexity of dLLM decoding.

\begin{table}[t]
\centering
\caption{\textbf{Cross-domain generalisation of RL-post-trained dLLMs.}
LLaDA-8B-Instruct~\citep{nie2025large} is post-trained on different source domains in Table~\ref{tab:dataset_stats}, and evaluated on 13 target-domain benchmarks. StableDRL~\citep{zhong2026stabilizing} is the default RL algorithm for all experiments. For each target benchmark, \textbf{Vanilla} uses the same source domain training set but uses the fixed block size $32$ without learnt block size selection. \textbf{C.} denotes Code Generation, and \textbf{Multi} denotes multi-domain RL. \colorbox{indomainbg}{Shaded diagonal cells} indicate in-domain RL, while \colorbox{multidomainbg}{shaded rows} indicate multi-domain RL. Following previous dLLM work, the best checkpoint accuracy is reported under a consistent zero-shot setting and is highlighted by {\color{purple}\textbf{best}} and {\color{teal}\underline{runner-up}}. Experiments with other dLLM backbones and different RL algorithms are provided in Sections~\ref{sec:dLLMs} and~\ref{sec:RL}.}
\vspace{-0.3cm}
\label{tab:full_cross_domain_llada}
\scriptsize
\setlength{\tabcolsep}{2.8pt}
\renewcommand{\arraystretch}{1.08}
\resizebox{\linewidth}{!}{
\begin{tabular}{@{}cl*{13}{c}@{}}
\toprule
\multirow{3}{*}{\textbf{Group}} 
& \multirow{3}{*}{\textbf{Source / Target}} 
& \multicolumn{3}{c}{\textbf{Mathematical Reasoning}} 
& \multicolumn{3}{c}{\textbf{Code Generation}} 
& \multicolumn{2}{c}{\textbf{Puzzle Solving}} 
& \multicolumn{3}{c}{\textbf{General Capabilities}} 
& \multicolumn{2}{c}{\textbf{Advanced Reasoning}} \\
\cmidrule(lr){3-5}
\cmidrule(lr){6-8}
\cmidrule(lr){9-10}
\cmidrule(lr){11-13}
\cmidrule(lr){14-15}
& 
& \textbf{Countdown} & \textbf{GSM8K} & \textbf{MATH500}
& \textbf{HumanEval} & \textbf{MBPP} & \textbf{KodCode}
& \textbf{Sudoku} & \textbf{KK}
& \textbf{HellaSwag} & \textbf{MMLU} & \textbf{ARC-E}
& \textbf{MMLU-Pro} & \textbf{ARC-C} \\
\midrule

\rowcolor{baserowbg}
& \textbf{LLaDA} & 16.80 & 76.19 & 32.00 & 28.66 & {\color{teal}\underline{33.60}} & 22.00 & 7.81 & 30.00 & 56.21 & 53.46 & 76.98 & 33.79 & 73.21 \\
\rowcolor{baserowbg}
\multirow{-2}{*}{\rotatebox[origin=c]{90}{\textbf{Base}}}
& \quad \textbf{+ SFT} & 15.23 & 75.59 & 32.20 & 28.05 & 30.40 & 19.40 & 8.20 & 32.00 & 55.65 & 55.58 & 77.65 & 34.03 & 69.80 \\

\midrule
\multirow{3}{*}{\rotatebox[origin=c]{90}{\textbf{Math}}}
& \textbf{Countdown} & \cellcolor{indomainbg}{\color{teal}\underline{\textbf{58.98}}} & 70.74 & 28.40 & 26.83 & 31.00 & 22.60 & 7.81 & 24.57 & 53.38 & 54.24 & 78.16 & 30.91 & 73.55 \\
& \textbf{GSM8K} & 16.02 & \cellcolor{indomainbg}{\color{teal}\underline{\textbf{81.35}}} & 32.60 & 27.44 & 32.20 & 22.60 & 10.55 & 30.57 & 58.07 & 56.22 & 80.51 & 33.96 & 75.51 \\
& \textbf{MATH500} & 14.06 & 77.33 & \cellcolor{indomainbg}{\color{purple}\textbf{35.40}} & 27.44 & 33.00 & 23.60 & 10.16 & 32.14 & 57.73 & 54.01 & 79.12 & 35.21 & {\color{teal}\underline{77.47}} \\

\midrule
{\rotatebox[origin=c]{90}{\textbf{C.}}}
& \textbf{KodCode} & 14.45 & 74.15 & 32.00 & \cellcolor{indomainbg}{\color{teal}\underline{\textbf{31.10}}} & \cellcolor{indomainbg}{\color{purple}\textbf{34.80}} & \cellcolor{indomainbg}{\color{teal}\underline{\textbf{28.20}}} & 12.11 & 27.43 & 54.79 & 53.28 & {\color{teal}\underline{82.07}} & 33.84 & 75.94 \\

\midrule
\multirow{2}{*}{\rotatebox[origin=c]{90}{\textbf{Puzzle}}}
& \textbf{Sudoku} & 6.64 & 68.23 & 30.40 & 26.22 & 32.40 & 23.40 & \cellcolor{indomainbg}{\color{teal}\underline{\textbf{25.39}}} & 33.29 & 57.24 & 56.77 & 80.09 & {\color{teal}\underline{36.50}} & 73.46 \\
& \textbf{KK} & 8.98 & 70.28 & 29.60 & 24.39 & 29.80 & 20.80 & 15.63 & \cellcolor{indomainbg}{\color{teal}\underline{\textbf{37.57}}} & {\color{teal}\underline{58.25}} & 55.62 & 81.10 & 34.89 & 74.32 \\

\midrule
\rowcolor{multidomainbg}
& \textbf{Vanilla} & 30.08 & 57.24 & 28.20 & 24.39 & 24.40 & 22.60 & 9.77 & 30.14 & 52.10 & 52.06 & 73.95 & 29.79 & 65.87 \\

\rowcolor{multidomainbg}
& \textbf{AdaBlock-dLLM} & 32.81 & 66.49 & 30.40 & 23.78 & 23.80 & 23.40 & 11.33 & 31.43 & 51.70 & 53.12 & 75.08 & 30.24 & 67.15 \\

\rowcolor{multidomainbg}
& \textbf{\textit{b1}} & 35.55 & 72.48 & 33.00 & 26.83 & 28.80 & 25.20 & 12.25 & 33.86 & 55.36 & {\color{teal}\underline{57.34}} & 79.25 & 30.08 & 68.86 \\


\rowcolor{multidomainbg}
\multirow{-4}{*}{\rotatebox[origin=c]{90}{\textbf{Multi}}}
& \textbf{HiBlock} & {\color{purple}\textbf{59.77}} & {\color{purple}\textbf{81.58}} & {\color{teal}\underline{\textbf{34.40}}} & {\color{purple}\textbf{32.32}} & {\color{teal}\underline{\textbf{33.60}}} & {\color{purple}\textbf{29.20}} & {\color{purple}\textbf{25.80}} & {\color{purple}\textbf{42.29}} & {\color{purple}\textbf{60.63}} & {\color{purple}\textbf{58.89}} & {\color{purple}\textbf{85.52}} & {\color{purple}\textbf{37.20}} & {\color{purple}\textbf{80.80}} \\
\bottomrule
\end{tabular}
}
\vspace{-0.6cm}
\end{table}

\vspace{-0.3cm}
\section{Experiments}
\vspace{-0.4cm}
\textbf{Setup.}
We follow most dLLM methods to evaluate HiBlock on 13 benchmarks covering code generation, mathematical reasoning, logical puzzles and general capabilities as shown in Table~\ref{tab:dataset_stats}. Following existing work~\citep{jiang2026blockr1}, we treat each benchmark as an individual domain for multi-domain post-training and cross-domain evaluation. The evaluation covers 6 popular dLLM backbones: LLaDA-8B-Instruct, LLaDA-1.5, Dream-Instruct-7B, SDAR-8B-Chat-b32, TraDo-8B-Instruct, and LLaDA2.0-16B. Unless stated otherwise, we adopt LLaDA-8B-Instruct~\citep{nie2025large} as the default backbone. Our multi-domain post-training and cross-domain evaluation setting follows existing work~\citep{jiang2026blockr1}. Following previous methods~\citep{zhao2025d1,wang2025d2,tang2025wd1,rojas2025gdpo,he2025mdpo,zhong2026stabilizing,ni2026flexibilitytrap,jiang2026blockr1}, we use pass@1 accuracy for most benchmarks. Knights-and-Knaves uses the mean per-puzzle fraction of correctly assigned character roles over all 700 puzzles, while Sudoku uses the mean per-puzzle fraction of correctly filled cells for evaluation.

\textbf{Baselines.}
We first compare HiBlock with existing dynamic block-size methods, including AdaBlock-dLLM~\citep{lu2025adablockdllm} and \textit{b1}~\citep{b1}, under a consistent multi-domain post-training and cross-domain evaluation protocol. As a plug-and-play framework, HiBlock can be integrated with existing GRPO-based RL methods for dLLMs to improve their performance. StableDRL~\citep{zhong2026stabilizing} is adopted as the default fixed-size RL post-training algorithm due to its strong empirical performance. We further integrate HiBlock with \textit{d1}~\citep{zhao2025d1}, \textit{wd1}~\citep{tang2025wd1} and GDPO~\citep{rojas2025gdpo} to evaluate its effectiveness with different RL algorithms. SFT follows \textit{d1} by the denoising cross-entropy objective.

\textbf{Implementation.}
We use 4 AMD MI300X GPUs for conducting the main experiments. StableDRL~\citep{zhong2026stabilizing} is used as the default RL algorithm because of its robust empirical performance. All methods follow the same training and evaluation settings unless their original designs require additional supervision or data construction. Following existing dLLM RL studies~\citep{zhao2025d1,tang2025wd1,rojas2025gdpo}, we report the best-performing checkpoints. For our training runs, checkpoints are evaluated every 100 steps and selected exclusively using held-out source-domain validation data. The detailed checkpoint selection protocol, rewards, and hyperparameters are provided in Appendix~\ref{app:reproduce}. Following existing work~\citep{jiang2026blockr1}, we use a default generation length of $256$ and a total budget of $128$ diffusion steps per response. At each diffusion step, two tokens are unmasked and finalised, giving $c/2$ diffusion steps per block of size $c$. This ensures a fair and consistent total denoising budget across all methods.

\vspace{-0.2cm}
\subsection{Overall Performance}
\label{exp:main}
\vspace{-0.2cm}
In Table~\ref{tab:full_cross_domain_llada}, we present the main cross-domain generalisation results of HiBlock. For the multi-domain setting, we reproduce \textit{b1} and AdaBlock-dLLM under a consistent cross-domain zero-shot evaluation protocol. Our main findings are: \textbf{(\romannumeral 1) HiBlock achieves the strongest overall performance across the evaluation benchmarks}, showing that jointly learning block-size selection and response generation enables more consistent generalisation than using a single predefined block size. \textbf{(\romannumeral 2) Direct multi-domain RL with a fixed block size does not reliably improve performance and can even cause negative transfer}, confirming that simply combining data from different domains cannot resolve their conflicting block-size preferences. In contrast, HiBlock adapts the decoding structure to each input and therefore accommodates diverse reasoning generation structures for different domain tasks. \textbf{(\romannumeral 3) HiBlock generalises more effectively than both single-domain RL and heuristic dynamic block-size methods}. Single-domain RL tends to specialise in its source domain and transfers inconsistently, while heuristic dynamic block-size methods adjust block boundaries using predefined rules without learning task-dependent block-size decisions. Overall, these results demonstrate that the block-size selection ability learnt from multiple source domains can effectively transfer to different target-domain tasks, leading to stronger cross-domain generalisation. 

\textbf{Further detailed analyses of ablations, effectiveness of block size policy, additional dLLM backbones and RL algorithms are provided in Sections~\ref{sec:ablation},~\ref{sec:block},~\ref{sec:dLLMs} and~\ref{sec:RL}, respectively. Detailed hyperparameter sensitivity, block-size conflict visualisation by rewards, longer generation length, and case study are provided in Appendix~\ref{sec:hyper}, \ref{sec:heatmap}, \ref{sec:length}, and~\ref{sec:case}, respectively.}

\vspace{-0.2cm}
\subsection{Ablation Study}
\label{sec:ablation}
\vspace{-0.2cm}
\begin{wraptable}{r}{0.49\textwidth}
\vspace{-0.5cm}
\centering
\caption{\textbf{Ablation study.} Accuracy (\%), inference throughput (tokens/s), and selected block size are averaged over Countdown, GSM8K, MATH500, and Sudoku. Throughput includes block size selection for HiBlock. \textbf{Vanilla Block Size Prompt} presents the same candidate block size set and prompts the dLLM to select one without learning block size policy. \textbf{w/o High-Level Policy} is the vanilla fixed-size baseline.}
\label{tab:ablation}
\vspace{-0.2cm}
\resizebox{\linewidth}{!}{%
\begin{tabular}{l|ccc}
\toprule
\textbf{Method} & \textbf{Avg. Acc.} & \textbf{Throughput} & \textbf{Avg. Block Size} \\
\midrule
Vanilla Block Size Prompt & 26.50 & 16.94 & 16.85 \\
w/o High-Level Policy ($c=32$) & 31.32 & {\color{purple}\textbf{26.51}} & 32.00 \\
w/o Block-Size Reward ($\alpha=0$) & {\color{teal}\underline{49.23}} & 20.75 & 18.70 \\
\rowcolor{academicBlue!20}
\textbf{HiBlock} & {\color{purple}\textbf{50.39}} & {\color{teal}\underline{24.78}} & 23.66 \\
\bottomrule
\end{tabular}}
\vspace{-0.2cm}
\end{wraptable}
Table~\ref{tab:ablation} examines the contribution of each HiBlock component. Vanilla Block Size Prompt uses the same candidate set without a learnt selector, and its resulting selections are nearly uniform across domains, indicating that prompting alone provides little task-dependent block-size preference, resulting in low throughput and inferior accuracy. Removing the high-level policy achieves higher throughput with a fixed block size of $32$, but substantially reduces accuracy as the same block size is used across all domains. Notably, Vanilla Block Size Prompt and HiBlock share the same candidate block-size set, while only HiBlock learns block-size selection from trajectory rewards. 
Removing the block-size reward maintains comparable accuracy but decreases the average block size and throughput. Since the fixed-size Vanilla baseline also changes training-time exploration, Table~\ref{tab:ablation} alone does not fully isolate the learnt selector. We therefore provide further controlled comparisons in Section~\ref{sec:controlled_ablations} to distinguish the contributions of multi-block training and learnt block-size selection.

\subsection{Analysis of Balanced Block-Size Exploration}
\label{sec:balanced_exploration}
\vspace{-0.2cm}
To investigate the effectiveness of balanced exploration, we compare HiBlock with a variant that independently samples block sizes from the high-level policy for each rollout within a GRPO group, while keeping the other training settings unchanged. As in Table~\ref{tab:balanced_exploration}, without balanced exploration, the high-level policy tends to favour smaller block sizes, limiting the exploration of other candidates. In contrast, balanced sampling without replacement ensures that each candidate block size is explored within a GRPO group. HiBlock consistently outperforms the unbalanced variant, showing the importance of sufficient block-size exploration for effective policy learning.

\begin{table*}[t]
\centering
\small
\caption{\textbf{Ablation of balanced block-size exploration.} Accuracy (\%) on four representative benchmarks with and without balanced exploration during RL training.}
\label{tab:balanced_exploration}
\vspace{-0.2cm}
\resizebox{0.65\textwidth}{!}{%
\begin{tabular}{lccccc}
\toprule
\textbf{Training Strategy} & \textbf{Countdown} & \textbf{GSM8K} & \textbf{MATH500} & \textbf{Sudoku} & \textbf{Avg.} \\
\midrule
HiBlock (w/o Balance) & 39.84 & 70.36 & 29.00 & 8.67 & 36.97 \\
\rowcolor{academicBlue!20}
\textbf{HiBlock (Balanced)} & \textbf{59.77} & \textbf{81.58} & \textbf{34.40} & \textbf{25.80} & \textbf{50.39} \\
\bottomrule
\end{tabular}}
\vspace{-0.6cm}
\end{table*}

\begin{wrapfigure}{r}{0.5\textwidth}
\vspace{-0.7cm}
\centering
    \centerline{\includegraphics[width=\linewidth]{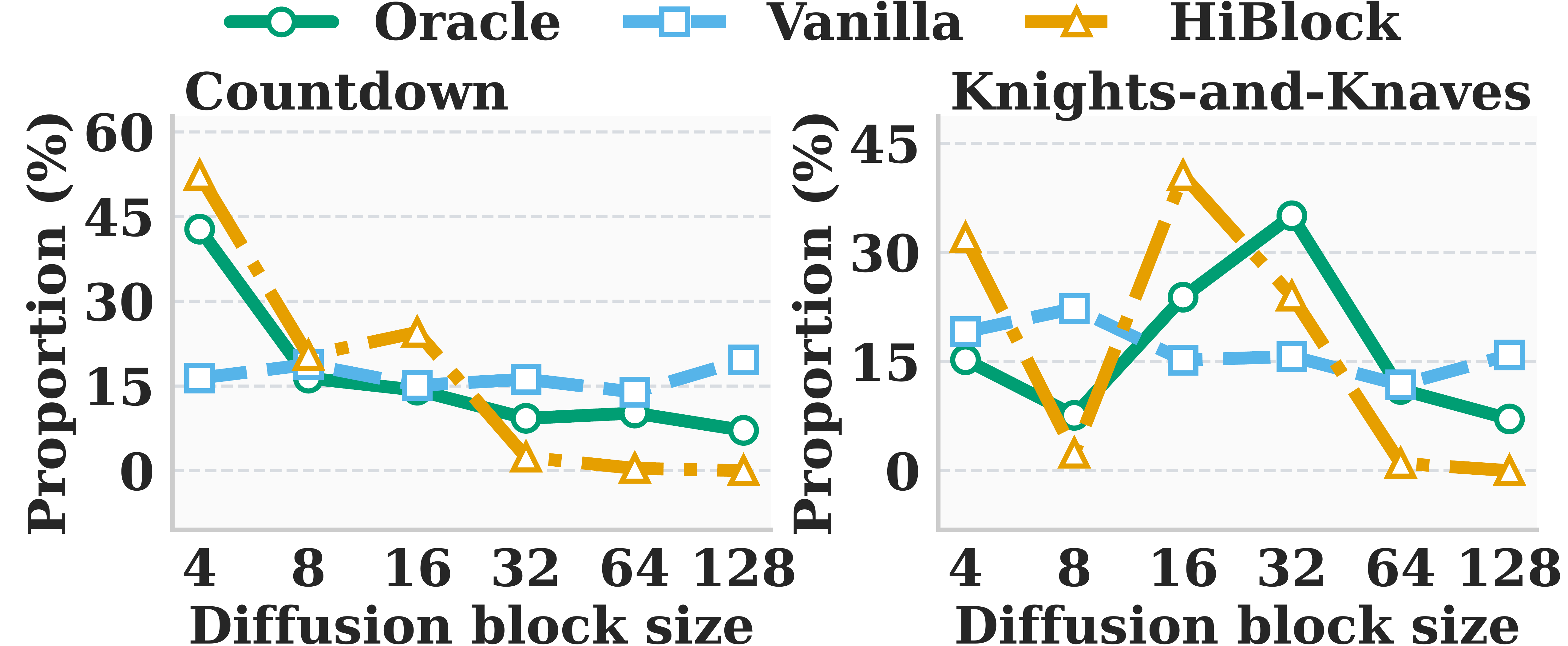}}
    \vspace{-0.2cm}
    \caption{\textbf{Effectiveness of block-size selection in HiBlock.} Oracle denotes the proportion of test examples for which each candidate size achieves the best performance. Vanilla uses prompt-based selection from the same block size set, while HiBlock uses the learnt block size policy.}
    \label{fig:block_policy}
    \vspace{-0.4cm}
\end{wrapfigure}
\subsection{Effectiveness of the Block-Size Policy}
\label{sec:block}
Figure~\ref{fig:block_policy} compares the block-size distributions selected by Oracle, Vanilla, and HiBlock. We evaluate $\{4,8,16,32,64,128\}$ because these block sizes are commonly adopted in existing dLLMs and can evenly divide the default generation length. For Oracle, we evaluate each test example using all candidates and record the proportion for which each size performs best, selecting the largest in the case of a tie to remain consistent with the block size efficiency preference in Eq.~\ref{eq:HiBlock_reward}. Vanilla directly prompts LLaDA-8B-Instruct to select one candidate before response generation. Its selections are nearly uniform across domains, indicating that prompt-only selection provides little task-dependent block-size preference. In contrast, \textbf{HiBlock's block size selection more closely follows the oracle block size distribution}, showcasing that its learnt policy effectively captures task-dependent block-size preferences for dLLMs.

\begin{wraptable}{r}{0.5\textwidth}
\centering
\vspace{-1.6cm}
\captionof{table}{\textbf{On generalisation to more dLLMs.} Each dLLM is post-trained via default StableDRL. The unshaded rows denote vanilla fixed-size baselines, while the shaded rows denote integration with HiBlock. Test accuracy is highlighted by {\color{purple}\textbf{best}} and {\color{teal}\underline{runner-up}}.}
\label{tab:more_dllms}
\vspace{-0.3cm}
\resizebox{\linewidth}{!}{%
\begin{tabular}{l|cccc}
\toprule
\textbf{Model} & \textbf{Countdown} & \textbf{GSM8K} & \textbf{MATH500} & \textbf{Sudoku} \\
\midrule
LLaDA-8B-Instruct & 30.08 & 57.24 & 28.20 & 9.77 \\
\rowcolor{academicBlue!20}
\quad + \textbf{HiBlock} & {\color{purple}\textbf{59.77}} & 81.58 & 34.40 & 25.80 \\
\midrule
LLaDA-1.5 & 25.39 & 66.41 & 24.40 & 12.27 \\
\rowcolor{academicBlue!20}
\quad + \textbf{HiBlock} & 57.42 & 80.29 & 35.20 & 24.86 \\
\midrule
Dream-Instruct-7B & 19.92 & 62.09 & 30.20 & 10.04 \\
\rowcolor{academicBlue!20}
\quad + \textbf{HiBlock} & 32.81 & 81.12 & 34.80 & {\color{purple}\textbf{28.90}} \\
\midrule
SDAR-8B-Chat-b32 & 24.22 & 70.36 & 25.40 & 10.61 \\
\rowcolor{academicBlue!20}
\quad + \textbf{HiBlock} & 46.09 & {\color{teal}\underline{83.02}} & {\color{teal}\underline{36.80}} & 24.37 \\
\midrule
TraDo-8B-Instruct & 26.95 & 58.83 & 23.60 & 14.33 \\
\rowcolor{academicBlue!20}
\quad + \textbf{HiBlock} & 30.47 & 65.73 & 34.60 & 21.94 \\
\midrule
LLaDA2.0-16B & 39.06 & 70.81 & 31.40 & 19.60 \\
\rowcolor{academicBlue!20}
\quad + \textbf{HiBlock} & {\color{teal}\underline{59.38}} & {\color{purple}\textbf{84.91}} & {\color{purple}\textbf{40.60}} & {\color{teal}\underline{28.73}} \\
\bottomrule
\end{tabular}}
\vspace{-0.2cm}
\captionof{table}{\textbf{On generalisation to different RL algorithms.} Each model is post-trained and evaluated on the same domain. HiBlock can be readily plugged into existing RL algorithms as it is orthogonal to those RL algorithms.}
\label{tab:more_rl_algorithms}
\resizebox{\linewidth}{!}{%
\begin{tabular}{l|cccc}
\toprule
\textbf{Method} & \textbf{Countdown} & \textbf{GSM8K} & \textbf{MATH500} & \textbf{Sudoku} \\
\midrule
LLaDA & 16.80 & 76.19 & 32.00 & 7.81 \\
\midrule
+ \textit{d1} & 25.39 & 77.03 & 33.40 & 15.06 \\
\rowcolor{academicBlue!20}
+ \textit{d1} + \textbf{HiBlock} & 30.47 & 79.08 & 34.80 & 20.31 \\
\midrule
+ GDPO & 17.97 & 76.57 & 32.20 & 9.94 \\
\rowcolor{academicBlue!20}
+ GDPO + \textbf{HiBlock} & 24.22 & 78.24 & 34.00 & 16.82 \\
\midrule
+ \textit{wd1} & 39.45 & 78.85 & 34.20 & 23.14 \\
\rowcolor{academicBlue!20}
+ \textit{wd1} + \textbf{HiBlock} & 44.53 & 81.12 & {\color{teal}\underline{35.60}} & {\color{teal}\underline{25.73}} \\
\midrule
+ StableDRL & {\color{teal}\underline{58.98}} & {\color{teal}\underline{81.35}} & 35.40 & 25.39 \\
\rowcolor{academicBlue!20}
+ StableDRL + \textbf{HiBlock} & {\color{purple}\textbf{59.38}} & {\color{purple}\textbf{82.11}} & {\color{purple}\textbf{35.80}} & {\color{purple}\textbf{26.09}} \\
\bottomrule
\end{tabular}}
\vspace{-1.6cm}
\end{wraptable}

\subsection{Generalisation to More dLLMs}
\label{sec:dLLMs}
We further evaluate whether HiBlock generalises to different dLLM backbones under the same multi-domain post-training and cross-domain evaluation settings. As in Table~\ref{tab:more_dllms}, integrating HiBlock consistently outperforms the vanilla multi-domain RL performance across model families and scales, indicating that the learnt block-size selection ability is not tied to a specific backbone. This showcases that \textbf{HiBlock can generalise to different dLLMs.}


\subsection{On Generalisation to More RL}
\label{sec:RL}
We further examine whether HiBlock can be integrated with different dLLM RL algorithms under their default single-domain post-training and evaluation settings in contrast to the multi-domain training setting in Table~\ref{tab:full_cross_domain_llada}. As shown in Table~\ref{tab:more_rl_algorithms}, plugging HiBlock into \textit{d1}, \textit{wd1}, GDPO and StableDRL consistently improves their performance across all four representative benchmarks, which are the most commonly evaluated datasets in previous methods~\citep{zhao2025d1, tang2025wd1}. This demonstrate that \textbf{HiBlock is not tied to a specific RL algorithm} and can consistently enhance different dLLM RL methods by adaptive block-size decoding.

\begin{table*}[h]
\centering
\small
\caption{\textbf{Ablation of learnt block-size selection.} Accuracy (\%) on four representative benchmarks using the same trained HiBlock checkpoint with different inference strategies.}
\label{tab:controlled_ablations}
\resizebox{1\textwidth}{!}{%
\begin{tabular}{lccccc}
\toprule
\textbf{Inference Strategy} & \textbf{Countdown} & \textbf{GSM8K} & \textbf{MATH500} & \textbf{Sudoku} & \textbf{Avg.} \\
\midrule
HiBlock ckpt + Random Shuffle & 28.91 & 62.24 & 27.40 & 6.42 & 31.24 \\
HiBlock ckpt + Fixed Size 32 & 36.72 & 67.85 & 28.60 & 6.69 & 34.97 \\
HiBlock ckpt + Validation-Selected Fixed Size & 42.58 & 75.51 & 30.20 & 12.17 & 40.12 \\
\rowcolor{academicBlue!20}
\textbf{HiBlock (Learnt Selection)} & \textbf{59.77} & \textbf{81.58} & \textbf{34.40} & \textbf{25.80} & \textbf{50.39} \\
\bottomrule
\end{tabular}}
\end{table*}
\subsection{Analysis of Learnt Block-Size Selection}
\label{sec:controlled_ablations}
To isolate the contribution of learnt block-size selection, we compare different inference strategies using the same trained HiBlock checkpoint in Table~\ref{tab:controlled_ablations}. Random Shuffle permutes HiBlock's selected block sizes across inputs within each benchmark, preserving their overall distribution. The validation-selected fixed size is chosen using source-domain validation data. HiBlock consistently outperforms all alternatives, showing the effectiveness of learnt input-dependent block size selection beyond multi block size training alone.

\section{Related Work}
\vspace{-0.2cm}
This work is related to three main research fields. \textbf{(1) Diffusion Large Language Models.} dLLMs generate text by iteratively denoising masked or corrupted tokens~\citep{sohl2015deep,campbell2022continuous,meng2022concrete,austin2023structureddenoisingdiffusionmodels,lou2024discretediffusionmodelingestimating,shi2024simplifiedgeneralizedmaskeddiffusion,sahoo2024simpleeffectivemaskeddiffusion,nie2024scaling,zhu2025llada,dream2025,nie2025large,bie2025llada20,bie2026llada21}. Many dLLMs further adopt block-based semi-autoregressive decoding~\citep{2025blockdiffusion}. \textbf{(2) Reinforcement Learning for dLLM Reasoning.} Recent dLLM RL studies improve reasoning through token-level or sequence-level policy optimisation~\citep{zhao2025d1,wang2025d2,tang2025wd1,ni2026flexibilitytrap,rojas2025gdpo,he2025mdpo,ou2025espo,wang2026spg,zhong2026stabilizing,zhu2026DiRL,DARE,jiang2026blockr1}. Most optimise response generation under a predefined block size and focus on single-domain post-training. Block-R1 is a dataset method that requires additional sample-level block-size labels and tailored training data, whereas HiBlock learns block-size selection directly from the original data. Therefore, Block-R1 is excluded to maintain a consistent data setting for all methods. \textbf{(3) Adaptive Block-Based Decoding.} Existing approaches dynamically adjust block-based decoding mainly at inference time~\citep{lu2025adablockdllm,shu2026deferredcommitment,ma2025dinfer,huang2025ctrldiff,lee2025testtimescaling,b1,wang2026commit, han2026s2d2, zou2026ahd, mou2026mbe}. In contrast, HiBlock learns a hierarchical block-size policy during multi-domain RL post-training and transfers the learnt selection ability to different target domain tasks. We provided additional details and discussions in Appendix~\ref{app:related}.

\section{Conclusion}
\vspace{-0.2cm}
In this paper, we propose \textbf{HiBlock}, a novel block-size policy learning framework for multi-domain post-training in dLLMs. HiBlock learns block-size selection by joint optimisation of block-size actions and response generation during multi-domain RL post-training for adaptive block-size decoding across different domains. HiBlock can be readily integrated with existing dLLM RL algorithms. Extensive experiments on 13 benchmarks, 6 dLLMs and 4 RL algorithms validate its effectiveness, providing a promising direction towards more effective multi-domain post-training of dLLMs.

\section*{Acknowledgements}
This research has been supported by Australian Research Council Projects (CE200100025, DP230101196 and DE250100919).
\section*{AI use statement}
AI tools were used solely to assist with grammar checking. We checked the technical content, experimental results, analysis, references, and all claims presented in the paper, and we remain fully responsible for the final manuscript.
\section*{Ethics statement}
\label{sec:ethics}
This study relies exclusively on publicly accessible pre-trained models, benchmark datasets, and research software used for their intended academic purposes. No new user data were collected, and the work does not involve human participants or human annotation. We therefore do not identify any additional ethical issues specific to the study.

\bibliography{iclr2027_conference}
\bibliographystyle{iclr2027_conference}
\newpage
\appendix

\section{Appendix Overview}
This appendix provides additional details and analyses of HiBlock:
\begin{itemize}[leftmargin=*, itemsep=1pt, topsep=2pt]
    \item Appendix~\ref{app:related} presents detailed related work on dLLMs, reinforcement learning, and adaptive block-based generation.
    \item Appendix~\ref{app:reproduce} provides implementation and reproducibility details, including dataset statistics, evaluation settings, and the complete HiBlock algorithm in Algorithm~\ref{alg:HiBlock}.
    \item Appendix~\ref{sec:hyper} analyses the sensitivity to the block-size reward coefficient $\alpha$.
    \item Appendix~\ref{sec:heatmap} visualises the cross-domain block-size conflict.
    \item Appendix~\ref{sec:length} analyses the scalability of HiBlock to longer generation length.
    \item Appendix~\ref{sec:multiseed} reports a multi-seed robustness analysis under the same RL setting.
    \item Appendix~\ref{sec:case} presents a case study of task-dependent block-size selection.
    \item Appendix~\ref{sec:limitations} presents a detailed limitation analysis.
\end{itemize}

\section{Detailed Related Work}
\label{app:related}

\subsection{Diffusion Large Language Models}
\label{app:dllm}
Diffusion Large Language Models (dLLMs) generate text by repeatedly recovering masked or corrupted tokens rather than predicting every token in a strictly left-to-right order~\citep{sohl2015deep,campbell2022continuous,meng2022concrete,austin2023structureddenoisingdiffusionmodels,lou2024discretediffusionmodelingestimating,shi2024simplifiedgeneralizedmaskeddiffusion,sahoo2024simpleeffectivemaskeddiffusion,nie2024scaling,zhu2025llada,dream2025,nie2025large}. This formulation allows multiple masked positions to be denoised jointly while maintaining dependencies through iterative refinement. Moreover, Dream~\citep{dream2025}, Mercury~\citep{labs2025mercuryultrafastlanguagemodels}, and other LLaDA-style models~\citep{nie2025large} also demonstrate the potential of diffusion-based text generation. Recent advanced models, including LLaDA2.0~\citep{bie2025llada20} and LLaDA2.1~\citep{bie2026llada21}, further extend the model scale and improve dLLM reasoning.

Many dLLMs adopt block-based semi-autoregressive decoding, where the response is divided into consecutive blocks, the blocks are completed sequentially, and masked positions within each active block are denoised jointly~\citep{2025blockdiffusion}. The block size determines both the number of positions processed within a block and the number of sequential block transitions required for generation. Smaller blocks provide finer-grained conditioning on previously completed tokens, whereas larger blocks reduce the number of block transitions. Since reasoning tasks may differ in their dependency structures and required intermediate verification, a single predefined block size may not be suitable for every task~\citep{xiong2025minimalistapproachllmreasoning,ye2024beyond,tang2026multiplexthinking}. This motivates learning block-size selection as part of the dLLM policy rather than treating it solely as an externally specified decoding configuration.

\subsection{Reinforcement Learning}
\label{app:reason}
Reinforcement learning (RL) has become a widely used post-training approach for improving language-model reasoning. Unlike supervised fine-tuning method, which trains models to imitate reference responses, RL directly optimises generated outputs using task rewards such as answer correctness, executable-code success, constraint satisfaction, and format validity. Representative policy optimisation methods include TRPO~\citep{schulman2015trust}, PPO~\citep{schulman2017proximal}, and Group Relative Policy Optimization (GRPO)~\citep{shao2024deepseekmath}.

GRPO removes the need for a separately trained value model by sampling a group of responses for the same prompt and estimating advantages from their relative rewards. This group-based formulation is particularly suitable for reasoning tasks because multiple valid solution paths may produce the same correct answer. Related analyses connect reasoning-oriented RL to reward-weighted regression, selective fine-tuning, and advantage-weighted learning~\citep{mroueh2025reinforcement,peng2019advantage,zhu2023fine,du2025simplifyrlhfrewardweightedsft,baheti2024leftoverlunchadvantagebasedoffline}. Rejection-sampling approaches such as RAFT~\citep{xiong2025minimalistapproachllmreasoning} similarly increase the likelihood of high-reward generations. Preference-based objectives, including DPO and its extensions~\citep{rafailov2023direct,azar2023generaltheoreticalparadigmunderstand,ethayarajh2024ktomodelalignmentprospect,wang2023reverseklgeneralizingdirect,hong2024orpomonolithicpreferenceoptimization}, provide another way to learn from comparative feedback without explicit value-function estimation.

\subsection{Reinforcement Learning for Block-Based dLLM Reasoning}
\label{app:rl}
Recent advancements in RL methods adapt policy optimisation to diffusion-based response generation in dLLMs. Earlier directions include multimodal diffusion reasoning such as MMaDA~\citep{yang2025mmada}, diffusion policy optimisation~\citep{ding2024diffusion,wang2022diffusion,wang2024fine,ma2025soft,zhang2025energy,lu2023contrastive}, reward-guided diffusion optimisation~\citep{zekri2025fine,huang2025reinforcing}, and PPO-style diffusion reasoning methods such as TraceRL~\citep{wang2025traceRL}. More recent work primarily builds on group-relative optimisation, including \textit{d1}~\citep{zhao2025d1}, \textit{d2}~\citep{wang2025d2}, \textit{wd1}~\citep{tang2025wd1}, JustGRPO~\citep{ni2026flexibilitytrap}, GDPO~\citep{rojas2025gdpo}, MDPO~\citep{he2025mdpo}, ESPO~\citep{ou2025espo}, SPG~\citep{wang2026spg}, StableDRL~\citep{zhong2026stabilizing}, DiRL~\citep{zhu2026DiRL}, and DARE~\citep{DARE}. Diffusion-Gibbs Alignment provides an alternative distribution matching formulation for dLLM RL~\citep{fan2026reinforcement}.

These methods differ mainly in how the likelihood of a diffusion response is estimated and how the group-relative advantage is applied. Token-level approaches, including \textit{d1}, \textit{d2}, \textit{wd1}, and JustGRPO, optimise token-wise likelihood terms or token-level weighting derived from completion rewards~\citep{zhao2025d1,wang2025d2,tang2025wd1,ni2026flexibilitytrap}. Sequence-level approaches, including GDPO, MDPO, ESPO, SPG, StableDRL, DiRL, and DARE, instead construct objectives over complete responses or denoising trajectories~\citep{rojas2025gdpo,he2025mdpo,ou2025espo,wang2026spg,zhong2026stabilizing,zhu2026DiRL,DARE}. Despite these differences, most methods generate all training rollouts under one predefined block size. They therefore optimise how the dLLM responds under a fixed block-based decoding structure but do not learn which block size should be selected for an individual task. Block-R1~\citep{jiang2026blockr1} addresses block-size differences through a different dataset-oriented approach. It evaluates teacher and student dLLMs under multiple candidate block sizes and assigns each training example a best-improved block-size label based on the teacher student reward gap. This produces sample-level block-size supervision but requires additional rollout computation, reward evaluation, filtering, and label construction before RL post-training. Its performance also depends on the specially constructed training dataset and the assigned block-size labels.

In contrast, HiBlock follows a different direction. It does not require predefined block-size annotations or specially tailored training samples. Instead, the high-level block-size policy and low-level block-based response-generation policy are jointly learnt through group-relative optimisation using the original multi-domain training data. To compare the considered RL methods under the same training data and without additional block-size labels, Block-R1 is excluded from the RL baselines in our comparison.

\subsection{Adaptive Block-Based Generation Methods}
\label{app:block_method}
Several recent studies improve block-based dLLM generation by modifying the inference process. AdaBlock-dLLM~\citep{lu2025adablockdllm} dynamically shortens a decoding block by detecting newline tokens under predefined confidence conditions. AHD enables early cross-block decoding based on token stability~\citep{zou2026ahd}, Multi-Block Editing revisits decoded tokens using cross-block context~\citep{mou2026mbe}, and S2D2 combines block diffusion drafting with autoregressive verification for training-free self-speculative decoding~\citep{han2026s2d2}. Deferred Commitment Decoding~\citep{shu2026deferredcommitment} uses a confidence-aware sliding window to postpone uncertain token decisions until more context becomes available. Other methods, including dInfer~\citep{ma2025dinfer}, CtrlDiff~\citep{huang2025ctrldiff}, and hidden semi-autoregressive experts for test-time scaling~\citep{lee2025testtimescaling}, improve decoding efficiency, controllability, or test-time computation. VSB~\citep{wang2026commit} selects variable block boundaries by examining whether token predictions remain consistent when future context is removed. \textit{b1}~\citep{b1} further learns dynamic reasoning-block boundaries by aligning the block structure with the progression of the generated reasoning process.

However, their block-size decisions generally depend on \textbf{externally specified block-control tokens, such as block-ending tokens~\citep{b1}, or hand-crafted cues, such as locating the next newline character~\citep{lu2025adablockdllm}.} Consequently, most of these methods do not enable dLLMs to autonomously learn block-size selection according to the input domain and task. This may also create a mismatch between post-training under a predefined block size and inference with adaptive block configurations. Moreover, these methods are not designed to transfer block-size selection across tasks from different domains, limiting their ability to support cross-domain generalisation.

In contrast, HiBlock learns block-size selection directly during multi-domain RL post-training. \textbf{Its high-level policy selects a model-native block-size action according to the input prompt, after which its low-level policy generates the response under the selected block-based decoding structure.} The learnt selection ability can therefore be transferred to different target domain tasks without predefined block-control tokens or fixed hand-crafted selection rules that are generally required in existing methods~\citep{b1, lu2025adablockdllm}.

\section{Additional Implementation Details}
\label{app:reproduce}
Our implementation code with our multi-domain post-training and evaluation framework is fully provided at \href{https://anonymous.4open.science/r/HiBlock-2026}{\textcolor{purple}{anonymous.4open.science/r/HiBlock-2026}}. In this section, we further provide more implementation details to facilitate reproducibility.

\begin{table}[ht]
\centering
\caption{\textbf{Dataset statistics for the HiBlock experiments.} Datasets without an official training split, such as HumanEval, MMLU, and MMLU-Pro, are used only for evaluation. All 13 benchmarks participate in evaluation. General capabilities cover knowledge-intensive, commonsense, and scientific-comprehension tasks, while advanced reasoning covers benchmarks requiring more complex knowledge integration and multi-step inference.}
\label{tab:dataset_stats}
\vspace{-0.2cm}
\resizebox{0.77\textwidth}{!}{
\begin{tabular}{llcc}
\toprule
\textbf{Category} &
\textbf{Dataset} &
\textbf{Train Size} &
\textbf{Test Size} \\
\midrule

\multirow{3}{*}{\textit{Code Generation}}
& MBPP      & 374   & 500 \\
& HumanEval & N/A   & 164 \\
& KodCode   & 9,285 & 500 \\
\midrule

\multirow{3}{*}{\textit{Mathematical Reasoning}}
& GSM8K     & 7,473   & 1,319 \\
& MATH500   & 7,500   & 500 \\
& Countdown & 240,632 & 256 \\
\midrule

\multirow{2}{*}{\textit{Logical Constraint Reasoning}}
& Knights-and-Knaves (KK) & 6,200     & 700 \\
& Sudoku                  & 1,000,000 & 256 \\
\midrule

\multirow{3}{*}{\textit{General Capabilities}}
& HellaSwag & 39,905 & 10,003 \\
& MMLU      & N/A    & 14,042 \\
& ARC-E     & 2,251  & 2,376 \\
\midrule

\multirow{2}{*}{\textit{Advanced Reasoning}}
& MMLU-Pro & N/A   & 12,032 \\
& ARC-C    & 1,119 & 1,172 \\
\bottomrule
\end{tabular}
}
\vspace{-0.2cm}
\end{table}

\subsection{Datasets and Cross-Domain Protocol}
Table~\ref{tab:dataset_stats} presents the statistics of the 13 benchmarks used in our experiments. Throughout this paper, we follow existing work~\citep{jiang2026blockr1} to regard a domain as a benchmark-level task distribution. Countdown, GSM8K, MATH500, KodCode, Sudoku, and Knights-and-Knaves form the six source domains for multi-domain post-training. Let $\mathcal{D}_{\mathrm{src}}$ denote this source-domain set. We define the fixed per-domain sampling size as $N_{\mathrm{bal}}=\min_{d\in\mathcal{D}_{\mathrm{src}}}N_d=6{,}200$, corresponding to the smallest training set among the six source domains, following the same implementation in existing multi-domain RL for dLLM benchmark~\citep{jiang2026blockr1}. HumanEval, MMLU, and MMLU-Pro are used only for evaluation because they do not provide suitable training splits for post-training. MBPP is also excluded from post-training because its training set is substantially smaller than those of the six source domains. For a target belonging to the six source domains, we follow a leave-one-domain-out protocol. The target domain is removed, and the remaining five source domains are used for post-training. For all other target benchmarks, post-training uses all six source domains. Therefore, target-domain data are excluded from RL post-training.

\paragraph{\textbf{Checkpoint selection.}}
For each training run, 10\% of the sampled source-domain data is held out for validation. Checkpoints are evaluated every 100 training steps, and selection never uses target test performance.

\textbf{(1) Source-domain targets.} Under leave-one-domain-out evaluation, checkpoints are selected using the held-out validation sets of the five participating source domains.

\textbf{(2) Unseen code targets.} For HumanEval and MBPP, checkpoint selection uses KodCode's held-out validation set.

\textbf{(3) Other unseen targets.} For HellaSwag, MMLU, ARC-E, MMLU-Pro, and ARC-C, a checkpoint is selected using the average validation performance across all six source domains.

\subsection{Training Configuration}
Unless otherwise stated, all experiments are conducted on four AMD Instinct MI300X GPUs, each with 192GB of memory. LLaDA-8B-Instruct~\citep{nie2025large} is used as the default dLLM backbone, and StableDRL~\citep{zhong2026stabilizing} serves as the primary RL algorithm due to its empirically strong performance. We further integrate HiBlock with \textit{d1}~\citep{zhao2025d1} and \textit{wd1}~\citep{tang2025wd1} to examine its compatibility with different dLLM RL objectives. The SFT baseline adopts the denoising cross-entropy implementation of \textit{d1}~\citep{zhao2025d1}.

We follow existing work~\citep{zhao2025d1, tang2025wd1} to apply Low-Rank Adaptation with rank $128$, scaling factor $64$, and dropout $0.05$. AdamW~\citep{loshchilov2017decoupled} is used with a learning rate of $3\times10^{-6}$, $\beta_1=0.9$, $\beta_2=0.99$, weight decay $0.1$, and a gradient clipping threshold of $0.2$ following existing dLLM work. The per-device training batch size is $12$, and the gradient accumulation step is $1$. Training uses bfloat16 precision, 4-bit quantisation, and Flash Attention 2~\citep{dao2023flashattention2}. For domains without an official training split, such as HumanEval, we use training data from a closely related domain with similar code task characteristics. Specifically, KodCode~\cite{xu2025kodcode} is used as the default code generation training set following GDPO~\cite{rojas2025gdpo}. The detailed configurations are in Table~\ref{tab:hierarchical_defaults}.

\subsection{HiBlock Configuration}
We follow the most common practice in prior dLLM studies~\citep{zhao2025d1, tang2025wd1, rojas2025gdpo, jiang2026blockr1} to adopt a default seed of 42  to ensure a fair comparison under a consistent setting for all methods and additionally report results over three random seeds in Appendix~\ref{sec:multiseed}. HiBlock adopts the candidate block-size set $\mathcal{C}_0=\{4,8,16,32,64,128\}$. This is because these candidates evenly divide the default maximum generation length of $256$ and are commonly adopted in block-based dLLM methods~\citep{jiang2026blockr1}. The rollout-group size is set to $G=6$, allowing each candidate block size to be evaluated exactly once for every input task through sampling without replacement.

The block-size reward coefficient is set to $\alpha=0.3$, the KL coefficient to $\beta=0.0$, and the clipping coefficient to $\epsilon=0.5$. The block-size action and its corresponding response are optimised within the same dLLM. Algorithm~\ref{alg:HiBlock} provides the complete procedure for balanced block-size exploration and hierarchical policy optimisation.

\subsection{Evaluation Protocol}
Following existing work~\citep{jiang2026blockr1}, we treat each benchmark as an individual domain for multi-domain post-training and cross-domain evaluation. Accordingly, our cross-domain evaluation focuses on transfer across benchmark-level domains rather than holding out entire task families. All methods are evaluated under a consistent zero-shot setting. Unless otherwise specified, the maximum response length is $256$, and generation uses $128$ diffusion steps to ensure a consistent comparison with existing methods~\citep{b1, zhao2025d1, tang2025wd1}. The 128 diffusion steps refer to the total denoising budget for each generated response. Fixed-block baselines use block size $32$, following common settings in existing dLLM RL methods~\citep{zhao2025d1,tang2025wd1,zhong2026stabilizing,ni2026flexibilitytrap}. 

We report pass@1 accuracy for benchmarks with deterministic final answers. Sudoku uses cell-level accuracy, measured as the average proportion of correctly filled initially empty cells across puzzles, while Knights-and-Knaves uses character role assignment accuracy, measured as the ratio of correctly assigned character roles following existing work~\citep{jiang2026blockr1}.

During inference, HiBlock selects a valid block size through candidate-constrained denoising using the original dLLM before response generation. In the Oracle analysis in Section~\ref{sec:block}, every test example is evaluated under all six candidate block sizes. When multiple candidates achieve the same maximum task reward, the largest block size is selected as a tie-breaker consistent with our block-size reward.

\paragraph{\textbf{Inference caching.}}
Following existing dLLM inference frameworks, such as Fast-dLLM~\citep{wu2025fastdllm}, AdaBlock-dLLM~\citep{lu2025adablockdllm}, and dInfer~\citep{ma2025dinfer}, our block-based inference implementation supports block-wise approximate KV caching. The cache is refreshed through a full-sequence forward pass at each block boundary, while subsequent denoising steps reuse cached context for active-block computation. This reduces redundant computation without modifying the learnt block-size policy.

\subsection{Task Reward Functions}
The domain-specific task rewards follow the evaluation requirements of their corresponding source domains in a consistent formulation with existing work~\citep{b1, zhao2025d1}. During HiBlock post-training, each task reward is combined with the block-size reward according to Eq.~\ref{eq:HiBlock_reward}. Note that our reward weight for all tasks remains the same with our baseline for a fair and consistent comparison~\citep{b1, zhao2025d1, tang2025wd1}.

\paragraph{\textbf{Countdown.}}
The final answer span is parsed to obtain an arithmetic expression. A reward of $1.0$ is assigned when the expression uses exactly the provided numbers and evaluates to the target value. An extractable but invalid or incorrect expression receives $0.1$, while an output without a valid expression receives $0$.

\paragraph{\textbf{GSM8K.}}
The task reward consists of formatting, answer-type, and correctness components. The formatting component evaluates the required reasoning and answer structure. The answer-type component checks whether the extracted answer is a valid integer, while the correctness component compares it with the reference answer.

\paragraph{\textbf{MATH500.}}
The formatting component checks whether the response contains a valid answer span and a boxed final answer. Mathematical correctness is evaluated using an equivalence checker between the extracted prediction and the reference solution.

\paragraph{\textbf{KodCode.}}
The code-format component verifies whether the response contains a syntactically valid Python code block. Valid programs are executed against the provided tests, and the execution reward is determined by the proportion of passed test cases.

\paragraph{\textbf{Sudoku.}}
The generated response is parsed as a $4\times4$ grid. The reward is computed as the proportion of originally empty cells whose predicted values match the reference solution.

\paragraph{\textbf{Knights-and-Knaves.}}
The response is parsed into character--role assignments. The primary reward is the proportion of characters correctly identified as knights or knaves, together with a default formatting component from existing methods~\citep{jiang2026blockr1} for producing a valid structured answer and fair comparison. We report the mean accuracy across 700 puzzles, where each puzzle is scored by the proportion of character roles predicted correctly.

\subsection{Default Hyperparameter Settings}
\label{app:hyperparameters}
Table~\ref{tab:hierarchical_defaults} summarises the default model, optimisation, and detailed configurations used in HiBlock. Our multi-domain RL settings and hyperparameter choices follow existing benchmarks for a consistent setting~\citep{jiang2026blockr1}.

\begin{table}[htbp]
\centering
\small
\caption{\textbf{Default hyperparameter settings of HiBlock following prior dLLM RL work~\citep{zhao2025d1, tang2025wd1}.} Our main experiments are implemented on four AMD Instinct MI300X GPUs, each with 192GB of memory.}
\label{tab:hierarchical_defaults}
\vspace{-0.2cm}
\resizebox{0.6\linewidth}{!}{
\begin{tabular}{lc}
\toprule
\textbf{Parameter} & \textbf{Default Value} \\
\midrule
\multicolumn{2}{c}{\textbf{Model and Precision}} \\
\midrule
Default backbone & LLaDA-8B-Instruct \\
Precision & bfloat16 \\
4-bit quantisation & true \\
Flash Attention 2 & true \\
LoRA rank & 128 \\
LoRA scaling factor & 64 \\
LoRA dropout & 0.05 \\
\midrule
\multicolumn{2}{c}{\textbf{Optimisation}} \\
\midrule
Seed & 42 \\
Learning rate & $3\times10^{-6}$ \\
Adam $\beta_1$ & 0.9 \\
Adam $\beta_2$ & 0.99 \\
Weight decay & 0.1 \\
Gradient clipping threshold & 0.2 \\
Warm-up ratio & 0.0001 \\
KL coefficient $\beta$ & 0.0 \\
Clipping coefficient $\epsilon$ & 0.5 \\
\midrule
\multicolumn{2}{c}{\textbf{Training and Generation}} \\
\midrule
Per-device training batch size & 12 \\
Gradient accumulation steps & 1 \\
Maximum training steps & 5,000 \\
Checkpoint evaluation interval & 100 \\
Maximum prompt length & 200 \\
Maximum response length & 256 \\
Diffusion steps & 128 \\
Rollout-group size $G$ & 6 \\
Candidate block sizes $\mathcal{C}_0$ & $\{4,8,16,32,64,128\}$ \\
Block-size reward coefficient $\alpha$ & 0.3 \\
Prompt masking probability & 0.15 \\
Remasking strategy & low confidence \\
\bottomrule
\end{tabular}}
\end{table}

\begin{algorithm}[ht]
\small
\caption{HiBlock Hierarchical Policy Optimisation}
\label{alg:HiBlock}
\KwIn{Domain datasets $\{\mathcal{D}_d\}_{d=1}^{D}$, domain-specific task reward $R_{\mathrm{task}}^{(d)}$, candidate block sizes $\mathcal{C}_0$, generation length $L$, rollout number $G$, dLLM policy $\pi_\theta$, and coefficients $\alpha$, $\beta$, $\epsilon$, and $\delta$.}
\KwOut{Optimised HiBlock policy $\pi_{\theta^\star}$.}

\tcp{Stage 1: Balanced Multi-Domain Data Pre-processing}
Construct $\mathcal{D}_{\mathrm{bal}}$ by
Eq.~\ref{eq:balanced_dataset}\;

\tcp{Stage 2: Hierarchical Block-Size Policy Construction}
Construct
$\mathcal{C}=\{c\in\mathcal{C}_0:c>0,\ c\mid L\}$\;

Form the hierarchical policy by
Eq.~\ref{eq:HiBlock_factorisation}\;
Initialise $\theta_{\mathrm{old}}\leftarrow\theta$\;

\For{each training iteration}{
    Sample a balanced mini-batch
    $\mathcal{B}\subseteq\mathcal{D}_{\mathrm{bal}}$\;

    \For{each input task $x\in\mathcal{B}$ from domain $d$}{
        \tcp{Stage 3: Balanced Block-Size Exploration}
        Initialise the remaining candidate set
        $\mathcal{C}_{\mathrm{rem}}\leftarrow\mathcal{C}$\;

        \For{$g=1,\ldots,G$}{
            \If{$\mathcal{C}_{\mathrm{rem}}=\varnothing$}{
                Reset
                $\mathcal{C}_{\mathrm{rem}}\leftarrow\mathcal{C}$\;
            }

            Randomly select $c_g$ from
            $\mathcal{C}_{\mathrm{rem}}$\;
            
            Remove $c_g$ from
            $\mathcal{C}_{\mathrm{rem}}$\;

            Generate $y_g$ by
            Eq.~\ref{eq:HiBlock_training_rollouts}\;
            Compute $R_{d,g}$ by
            Eq.~\ref{eq:HiBlock_reward}\;
            Set
            $\mathcal{I}_g
            \leftarrow
            \mathcal{I}_g^{\mathrm{blk}}
            \cup
            \mathcal{I}_g^{\mathrm{resp}}$\;
        }

        \tcp{Stage 4: Joint Hierarchical Policy Optimisation}
        Compute $\widehat{A}_{d,g}$ for all $g$ by
        Eq.~\ref{eq:HiBlock_advantage}\;
        Compute
        $N_x\leftarrow\sum_{g=1}^{G}|\mathcal{I}_g|$\;
        Compute $\rho_{g,i}(\theta)$ for all
        $g$ and $i\in\mathcal{I}_g$ using the
        joint masked-completion surrogate\;
    }

    Update $\theta$ by maximising
    Eq.~\ref{eq:HiBlock_objective} over $\mathcal{B}$\;
    Update $\theta_{\mathrm{old}}\leftarrow\theta$\;
}

Set $\theta^\star\leftarrow\theta$\;
\Return{$\pi_{\theta^\star}$}\;
\end{algorithm}

\newpage
\begin{table}[t]
\centering
\begin{minipage}{\textwidth}
\centering
\caption{\textbf{Sensitivity analysis.} We evaluate HiBlock with different values of $\alpha$ under the same multi-domain post-training and cross-domain zero-shot evaluation settings. \textbf{Fixed size baseline} denotes the Vanilla multi-domain StableDRL baseline with block size $32$ from its official implementation. Test accuracy is highlighted by {\color{purple}\textbf{best}} and {\color{teal}\underline{runner-up}} among the HiBlock variants.}
\label{tab:alpha_sensitivity}
\vspace{-0.3cm}
\resizebox{0.6\linewidth}{!}{%
\begin{tabular}{l|ccccc}
\toprule
\textbf{Method} & \textbf{Countdown} & \textbf{GSM8K} & \textbf{MATH500} & \textbf{Sudoku} & \textbf{Avg.} \\
\midrule
Fixed size baseline & 30.08 & 57.24 & 28.20 & 9.77 & 31.32 \\
\midrule
HiBlock ($\alpha=0$) & {\color{teal}\underline{57.81}} & 80.97 & 33.40 & 24.73 & 49.23 \\
HiBlock ($\alpha=0.1$) & 56.64 & 81.35 & 34.00 & {\color{teal}\underline{26.17}} & {\color{teal}\underline{49.54}} \\
\rowcolor{academicBlue!20}
HiBlock ($\alpha=0.3$) & {\color{purple}\textbf{59.77}} & {\color{purple}\textbf{81.58}} & {\color{teal}\underline{34.40}} & 25.80 & {\color{purple}\textbf{50.39}} \\
HiBlock ($\alpha=0.5$) & 55.47 & {\color{teal}\underline{81.43}} & {\color{purple}\textbf{34.60}} & {\color{purple}\textbf{26.32}} & 49.46 \\
HiBlock ($\alpha=1.0$) & 55.47 & 80.89 & 34.00 & 25.78 & 49.04 \\
\bottomrule
\end{tabular}}
\end{minipage}
\end{table}
\section{Hyperparameter Sensitivity Analysis}
\label{sec:hyper}
Table~\ref{tab:alpha_sensitivity} examines the sensitivity of HiBlock to the block-size reward coefficient $\alpha$. \textbf{HiBlock remains stable across different values of $\alpha$} and consistently outperforms the fixed-size baseline on all four benchmarks. Setting $\alpha=0$ causes only a moderate reduction, indicating that the improvements primarily arise from learning task-dependent block-size selection rather than solely from the block-size reward. Values between $0.1$ and $0.5$ achieve comparable performance, with $\alpha=0.3$ obtaining the highest average accuracy. Increasing $\alpha$ to $1.0$ leads to a slight decrease because an excessively strong preference for larger blocks may reduce reasoning quality. Overall, the results show that \textbf{HiBlock is not sensitive to the choice of $\alpha$}.

\newpage
\section{Visualisation of Block-Size Conflict}
\label{sec:heatmap}
\begin{wrapfigure}{r}{0.49\textwidth}
    \vspace{-1cm}
    \centering
    \centerline{\includegraphics[width=1\linewidth]{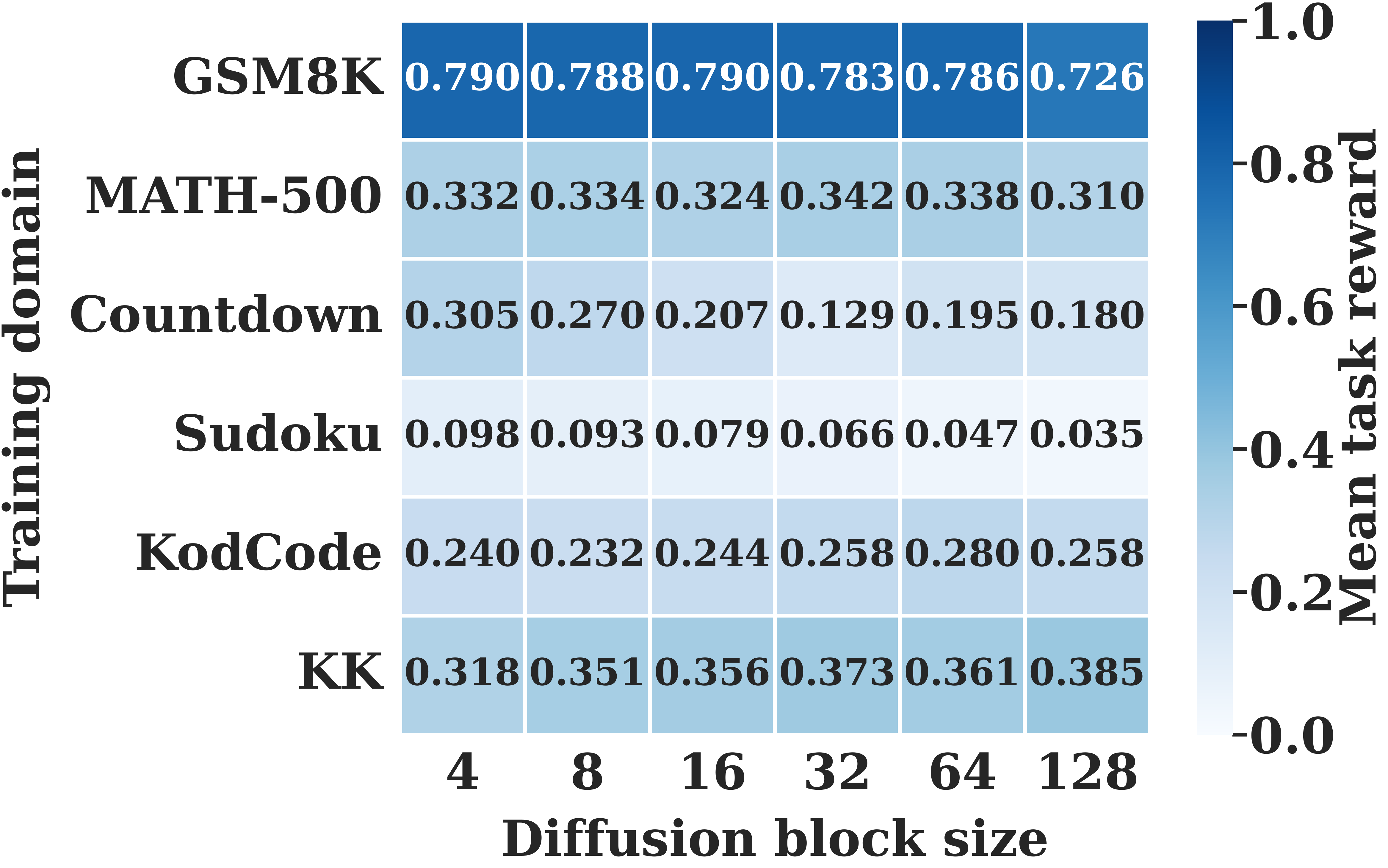}}
    \vspace{-0.3cm}
    \caption{\textbf{Task rewards under different block sizes across training domains.} Each cell reports the mean task reward of LLaDA-8B-Instruct on the corresponding training set. Different domains exhibit distinct block-size preferences. Such informative reward distributions are often neglected by existing dLLM RL methods but can be exploited to learn block-size selection.}
    \label{fig:heatmap}
    \vspace{-1.2cm}
\end{wrapfigure}

Figure~\ref{fig:heatmap} visualises the mean task reward achieved by LLaDA-8B-Instruct on the training set of each domain under different block sizes. The results show that rewards vary differently with block size across domains, and \textbf{no single block size is consistently preferred}. This reveals a \textbf{cross-domain block-size conflict}, where different domains favour different decoding strategies. For example, GSM8K favours smaller blocks, whereas Knights-and-Knaves performs better with relatively larger blocks. These rich block-size reward distributions motivate HiBlock to evaluate diverse block sizes within each GRPO rollout group and learn \textbf{task-dependent block-size selection} from trajectory rewards, rather than enforcing one fixed block size across all domains.


\section{Scalability to Longer Generation Length}
\label{sec:length}
\vspace{-0.3cm}
We further examine whether HiBlock scales to a longer maximum generation length. Vanilla and HiBlock are post-trained by the default StableDRL algorithm on the same multi-domain data as in Table~\ref{tab:full_cross_domain_llada} using generation lengths of 256 and 512. As shown in Table~\ref{tab:long_generation}, increasing the generation length generally improves both methods by providing more space for reasoning. HiBlock consistently outperforms the vanilla under both lengths, demonstrating that its hierarchical block-size policy remains effective for longer response generation.
\begin{table}[ht]
\centering
\vspace{-0.2cm}
\caption{\textbf{Scaling to longer generation lengths.} Vanilla and HiBlock are post-trained on the same multi-domain data using maximum generation lengths of 256 and 512.}
\label{tab:long_generation}
\resizebox{0.5\linewidth}{!}{%
\begin{tabular}{l|cc|cc|cc}
\toprule
\multirow{2}{*}{\textbf{Method}} & \multicolumn{2}{c|}{\textbf{GSM8K}} & \multicolumn{2}{c|}{\textbf{MATH500}} & \multicolumn{2}{c}{\textbf{Sudoku}} \\
& \textbf{256} & \textbf{512} & \textbf{256} & \textbf{512} & \textbf{256} & \textbf{512} \\
\midrule
Vanilla & 57.24 & 73.62 & 28.20 & 31.80 & 9.77 & 14.06 \\
\rowcolor{academicBlue!20}
\textbf{HiBlock} & 81.58 & 84.23 & 34.40 & 35.60 & 25.80 & 26.90 \\
\bottomrule
\end{tabular}}
\vspace{-0.6cm}
\end{table}

\section{Multi-Seed Robustness Analysis}
\label{sec:multiseed}
\vspace{-0.3cm}
To examine the robustness of HiBlock across different random seeds, we repeat the main multi-domain RL experiments using three random seeds under the default LLaDA-8B-Instruct setting. Following the multi-domain evaluation in Table~\ref{tab:full_cross_domain_llada}, we compare the baseline multi-domain RL with HiBlock on four representative benchmarks, including Countdown, GSM8K, MATH500, and Sudoku, following the dataset choice in most existing dLLM studies~\citep{zhao2025d1,b1}. Both methods use the same multi-domain training data, cross-domain evaluation protocol and base RL algorithm (StableDRL), with Vanilla using the fixed block size $32$ and HiBlock learning adaptive block-size selection. All training and evaluation configurations are kept unchanged across runs except for the random seed.

\begin{table}[ht]
\centering
\caption{\textbf{Multi-seed robustness analysis.} Results are reported as mean $\pm$ standard deviation over three random seeds generated using NumPy in Python. Vanilla and HiBlock use the same multi-domain training data and cross-domain evaluation setting as in Table~\ref{tab:full_cross_domain_llada}.}
\label{tab:multiseed}
\vspace{-0.2cm}
\resizebox{0.72\linewidth}{!}{%
\begin{tabular}{l|cccc}
\toprule
\textbf{Method} & \textbf{Countdown} & \textbf{GSM8K} & \textbf{MATH500} & \textbf{Sudoku} \\
\midrule
Vanilla & $30.47 \pm 4.61$ & $55.83 \pm 0.58$ & $30.13 \pm 1.60$ & $11.24 \pm 3.47$ \\
\rowcolor{academicBlue!20}
\textbf{HiBlock} & $\mathbf{57.42 \pm 2.82}$ & $\mathbf{81.40 \pm 0.61}$ & $\mathbf{34.07 \pm 0.58}$ & $\mathbf{26.03 \pm 0.35}$ \\
\bottomrule
\end{tabular}}
\vspace{-0.2cm}
\end{table}
As shown in Table~\ref{tab:multiseed}, HiBlock consistently achieves higher mean performance than baseline multi-domain RL on all four benchmarks. The relatively small standard deviations further indicate that the improvements of HiBlock are stable across different random seeds. Notably, to the best of our knowledge, many dLLM baseline studies~\citep{zhao2025d1, rojas2025gdpo, he2025mdpo, b1, zhong2026stabilizing} do not generally report multi-seed results, so our three-seed evaluation therefore provides an additional robustness assessment beyond their standard evaluation settings. These results provide additional evidence that the cross-domain improvements observed in HiBlock are not specific to a single seed.

\section{Detailed Case Study}
\label{sec:case}
Table~\ref{tab:case_study} compares the vanilla fixed-size decoding baseline and HiBlock on the same mathematical reasoning problem from GSM8K with LLaDA-8B-Instruct. With the fixed block size of $32$, the decoding block spans a long reasoning segment and the subsequent generation fails to preserve the previously derived intermediate state. As a result, the model incorrectly reuses the original total revenue of \$40 rather than the remaining revenue after the small-pizza sales, which disrupts the reasoning chain and produces the incorrect answer of five.

In contrast, HiBlock selects block size $4$ for the same input. Although the block boundaries do not necessarily align with complete sentences, the more frequent conditioning on completed tokens better preserves the intermediate values of \$16 and \$24 across successive blocks. The model consequently maintains a more coherent calculation and obtains the correct answer of three. This case further supports that task-dependent block-size selection can better preserve reasoning continuity than applying one fixed block size to every input task.

\begin{table}[t]
\centering
\caption{\textbf{Case study of adaptive block-size selection.}
The fixed-size baseline and HiBlock answer the same mathematical reasoning problem from GSM8K. The fixed-size baseline uses block size $32$, while HiBlock selects block size $4$. Grey vertical bars indicate illustrative decoding-block boundaries. Red text highlights the disrupted reasoning transition, while green text highlights the preserved intermediate state. For readability, special tokens such as end-of-sentence markers and exact tokenizer-level segmentation are hidden.}
\label{tab:case_study}
\vspace{-0.3cm}
\small
\setlength{\tabcolsep}{5pt}
\renewcommand{\arraystretch}{1.18}
\begin{tabularx}{\textwidth}{
@{}p{0.14\textwidth}
p{0.11\textwidth}
X
p{0.09\textwidth}@{}}
\toprule
\textbf{Method}
&
\textbf{Block Size}
&
\textbf{Step-by-Step Generation with Block Boundaries}
&
\textbf{Result}
\\
\midrule

\multicolumn{4}{p{0.97\textwidth}}{
\textbf{Input:}
The pizzeria sells small pizzas for \$2 and large pizzas for \$8.
They sold \$40 in pizzas. If they sold 8 small pizzas, how many large pizzas did they sell?
}
\\
\midrule

Fixed-size
&
$32$
&
\textbf{Step 1:} Eight small pizzas cost
$8\times \$2=\$16$.

\textbf{Step 2:} Subtracting this amount from the total, the remaining revenue from
\textcolor{gray}{\;\textbf{$\vert$}\;}
\textcolor{mydarkred}{large pizzas is \$40.}

\textcolor{mydarkred}{
\textbf{Step 3:} Since each large pizza costs \$8, the number of large pizzas is
$\$40\div \$8=5$.
}
&
\textcolor{mydarkred}{\textbf{Incorrect}}
\\

\midrule

\rowcolor{academicBlue!15}
\textbf{HiBlock}
&
$\mathbf{4}$ \textbf{(selected)}
&
\textbf{Step 1:} Eight small
\textcolor{gray}{\;\textbf{$\vert$}\;}
pizzas cost
$8\times \$2$
\textcolor{gray}{\;\textbf{$\vert$}\;}
$=\$16$.

\textbf{Step 2:} The remaining
\textcolor{gray}{\;\textbf{$\vert$}\;}
revenue is
$\$40-\$16$
\textcolor{gray}{\;\textbf{$\vert$}\;}
$=\$24$.

\textcolor{mygreen}{
\textbf{Step 3:} Since each
\textcolor{gray}{\;\textbf{$\vert$}\;}
large pizza costs
\$8, the number
\textcolor{gray}{\;\textbf{$\vert$}\;}
of large pizzas is
$\$24\div \$8=3$.
}
&
\textcolor{mygreen}{\textbf{Correct}}
\\

\bottomrule
\end{tabularx}
\vspace{-0.2cm}
\end{table}

\section{Limitations}
\label{sec:limitations}
Following most existing block-based dLLM settings, HiBlock constrains block-size selection to a predefined candidate set whose values evenly divide the generation length. This design simplifies block partitioning and maintains compatibility with commonly used decoding implementations. However, it potentially limits the model from selecting irregular or extreme block sizes outside the candidate set, even when such sizes might be beneficial for particular tasks. The learnt block-size policy is therefore adaptive only within the predefined search space. Extending HiBlock to support arbitrary block sizes and more flexible block partitioning remains an important direction, yet is beyond the current scope.

\end{document}